\documentclass[letterpaper]{article} % DO NOT CHANGE THIS
\usepackage{aaai2027}
\usepackage[hyphens]{url}  % DO NOT CHANGE THIS
\usepackage{graphicx} % DO NOT CHANGE THIS
\usepackage{natbib}  % DO NOT CHANGE THIS AND DO NOT ADD ANY OPTIONS TO IT
\usepackage{caption} % DO NOT CHANGE THIS AND DO NOT ADD ANY OPTIONS TO IT
\usepackage{float}

\usepackage{amsmath}
\usepackage{array}
\usepackage{booktabs}
\usepackage{multirow}
\usepackage{listings}
\lstdefinestyle{promptblock}{
    basicstyle=\ttfamily\scriptsize,
    columns=fullflexible,
    breaklines=true,
    breakatwhitespace=true,
    breakindent=1em,
    keepspaces=true,
    showstringspaces=false,
    frame=single,
    framesep=3pt,
    aboveskip=4pt,
    belowskip=4pt,
    xleftmargin=2pt,
    xrightmargin=2pt
}

\title{SplatWorlds: Scaling Visual Environment Diversity with 3D Gaussian Splatting World Model for Generalizable Robot Manipulation}
\author{Wenzhi He, Yang Li\corresponding}
\affiliations{
    East China Normal University\\
    51285901076@stu.ecnu.edu.cn, yli@cs.ecnu.edu.cn
}

\begin{document}

\maketitle

\begin{abstract}
Vision--language--action (VLA) models and visuomotor policies have advanced robot manipulation, yet their generalization to unseen environments remains limited by the lack of environment diversity in training data. Real-world data collection is costly, while existing synthetic data generation approaches often struggle to simultaneously achieve environment diversity, visual realism, scalability, and efficiency. We introduce SplatWorlds, a generative robot data engine built on 3D Gaussian Splatting (3DGS) world model that efficiently scales visual environment diversity. Our key insight is to decouple static visual environments from dynamic robot--object interactions. SplatWorlds automatically generates diverse and visually realistic 3DGS scenes, converts them into robot manipulation environments, collects physics-grounded interaction seeds once, and reuses them across multiple environments through low-cost offline environment recomposition. On a single H20 GPU, offline recomposition takes 3.2 seconds per sample, providing a $2{,}076.8\times$ marginal speedup over the 2D world model Cosmos~3. Moreover, we construct SplatWorlds-1K with 1,116\enspace3DGS manipulation environments for diverse robot data synthesis, and SplatWorlds-Benchmark for policy evaluation across four unseen environment sources. Across these environments, $\pi_{0.5}$ trained on SplatWorlds data achieves an average success rate of 82.7\%, compared with 72.4\% for the best RoboSplat setting. When combined with limited real-world data, SplatWorlds further improves the real-world success rate of $\pi_{0.5}$ from 72.2\% to 91.1\%. These results demonstrate efficient scaling of environment diversity and improved cross-environment generalization.
\end{abstract}

\begin{links}
    \textbf{Project Page:}~\url{https://vpx-ecnu.github.io/SplatWorlds-web}
\end{links}

\section{Introduction}

Scaling laws have driven rapid progress across deep learning: large, diverse, and high-quality datasets consistently improve model generalization. Robot manipulation has similarly benefited from large-scale data, enabling increasingly capable visuomotor and vision--language--action (VLA) policies \citep{zhao2023learning,kim2024openvla,black2024pi_0,intelligence2025pi_}. Nevertheless, these policies still exhibit limited generalization to unseen environments. Increasing the number of trajectories alone is insufficient; robust cross-environment generalization also requires systematically expanding environment diversity while preserving data quality.

\begin{figure}[!t]
    \centering
    \includegraphics[width=\columnwidth]{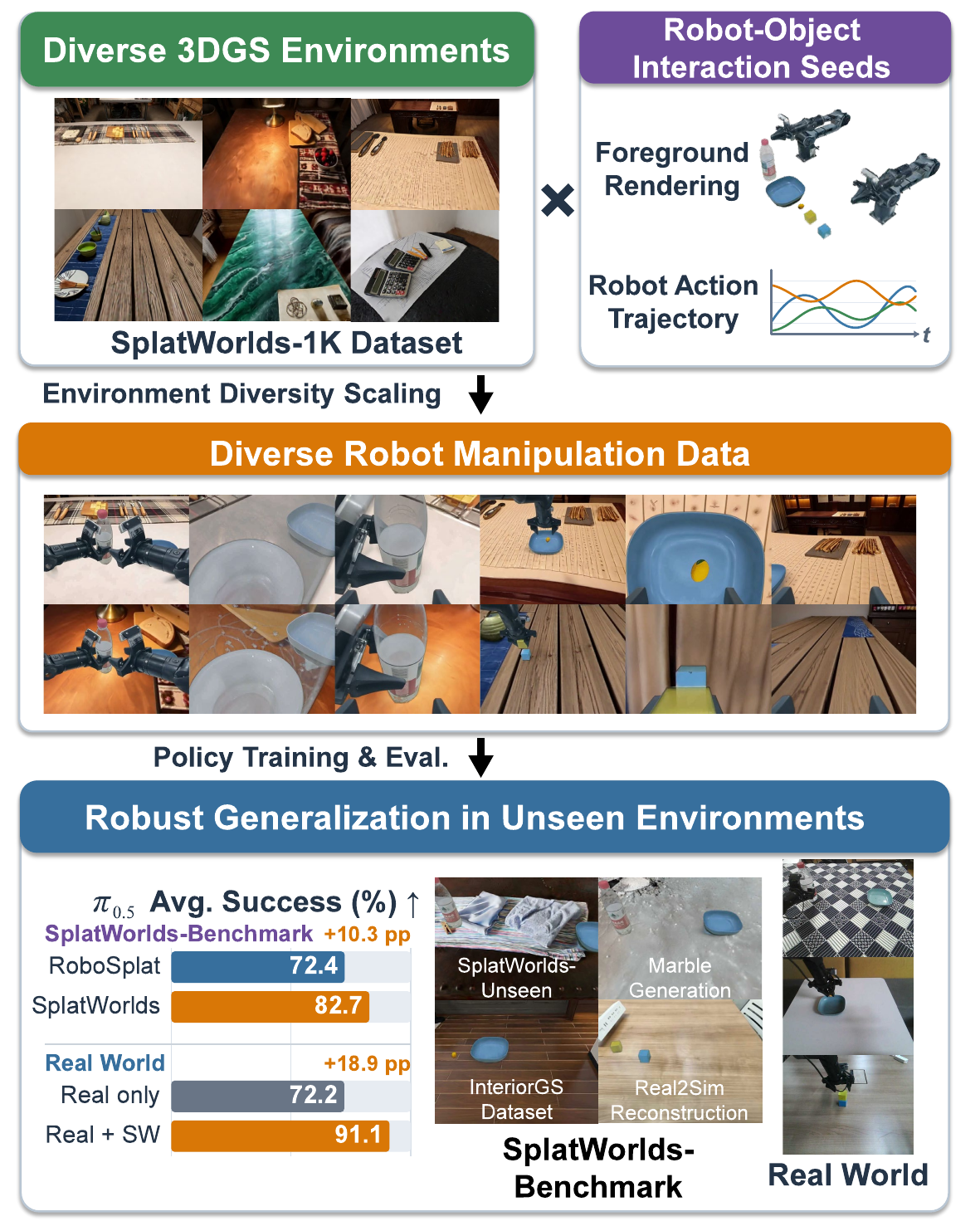}
    \caption{SplatWorlds scales visual environment diversity for generalizable robot manipulation. SplatWorlds-1K supports diverse data synthesis, while SplatWorlds-Benchmark evaluates policy generalization across four unseen environment sources. Training with SplatWorlds data improves both benchmark and real-world performance.}
    \label{fig:teaser}
\end{figure}

However, robot manipulation inherently faces data scarcity, making environment diversity difficult to scale. Real-world demonstrations require substantial hardware time and human effort and are typically collected in a small number of fixed physical environments \citep{hu2024data,torne2024robot}. Synthetic data offer a lower-cost, more scalable alternative, but conventional simulation often leaves a substantial visual gap between simulated and real robot observations \citep{mittal2023orbit,geng2025roboverse}. This visual gap can limit policy generalization to unseen environments.

Recent Real2Sim methods narrow this visual gap by reconstructing digital twins of real scenes with 3D Gaussian Splatting (3DGS) \citep{kerbl20233d,qureshi2025splatsim,han2025re,yang2025novel}. However, these methods depend on manually captured images or videos, making it difficult to systematically scale environment diversity. Some approaches diversify scene appearance through color transformations or background replacement with image-mapped Gaussian planes, but these augmentations can reduce visual realism \citep{yang2025novel,liu2025abc,liu2026gt2}.

Diffusion-based 2D world models provide another route to visually realistic robot data \citep{jang2025dreamgen,ali2025world,nvidia2026cosmos3}. These methods typically generate each video separately, which limits data reuse and incurs substantial generation cost when the same interaction must be transferred to many environments. They may also struggle to preserve consistency across independently generated camera views, whereas modern robot policies commonly rely on multi-view visual observations.

To address these limitations, we present \textbf{SplatWorlds}, a generative robot data engine built on a 3DGS world model that systematically scales environment diversity at low cost. SplatWorlds decouples static visual environments from dynamic robot--object interactions (Figure~\ref{fig:teaser}). It first generates large-scale, diverse 3DGS scenes and identifies robot-compatible workspaces within them. It then collects physics-grounded manipulation trajectories through motion planning and physics simulation and stores successful trajectories as reusable interaction seeds. Finally, it recomposes each seed offline with different 3DGS environments through background re-rendering and foreground compositing. This preserves the state--action labels while changing the static visual environment. We optionally use a diffusion-based module to repair rendering artifacts in generated 3DGS scenes.

Unlike Real2Sim methods whose environment diversity depends on manual scene capture and reconstruction, SplatWorlds automatically generates a large pool of diverse 3DGS environments. Compared with the one-off video generation of the 2D world model Cosmos~3, offline environment scaling takes only 3.2 seconds per sample on H20, corresponding to a $2{,}076.8\times$ marginal speedup. With optional diffusion-based artifact repair, SplatWorlds retains a $32.5\times$ speed advantage.

Our main contributions are summarized as follows:
\begin{itemize}
    \item We introduce SplatWorlds, a generative robot data engine built on 3DGS world model that efficiently scales environment diversity in robot manipulation data.
    \item We construct SplatWorlds-1K, a 3DGS dataset of 500 scenes with 1,116 diverse robot manipulation environments for robot data synthesis, and SplatWorlds-Benchmark for evaluating generalization across multiple unseen environment sources: generated scenes, Real2Sim reconstructions, and existing 3DGS datasets.
    \item We systematically study how environment diversity affects unseen-environment generalization and show that it benefits both visuomotor and VLA policies.
\end{itemize}

\section{Related Work}

\subsection{World Models for Robotics}

World models in robotics can support data generation and policy learning; we focus on the former. GWM and ManiGaussian learn scene dynamics with 3D Gaussian representations for policy learning \citep{lu2025gwm,lu2024manigaussian}. Recent 2D video world models synthesize realistic, action-conditioned robot interactions \citep{zhu2025irasim,guo2025ctrl,gao2026dreamdojo,nvidia2026cosmos3,wang2026interactive}, with advances in long-horizon rollouts \citep{guo2025ctrl,gao2026dreamdojo,wang2026interactive} and joint multi-view prediction \citep{guo2025ctrl}. However, their outputs are typically environment-specific videos, requiring a new generation pass for each target environment and thus incurring high marginal cost. In contrast, 3D world models such as HY-World~2.0 and Marble produce persistent and reusable 3D scenes \citep{hyworld2026,marble2025}, but do not directly provide the scene information needed for robot manipulation. SplatWorlds fills this gap by converting generated 3D worlds into robot-compatible environments for data synthesis.

\subsection{Real2Sim}

Real2Sim methods reconstruct digital twins for synthetic data generation and policy evaluation \citep{jain2025polaris,jiang2025gsworld}. 3DGS-based systems reconstruct scenes, robots, or objects to reduce the appearance gap between simulation and real observations \citep{qureshi2025splatsim,han2025re,yang2025novel,yu2025real2render2real,tao2025robopearls}. These methods provide high-fidelity rendering of captured spaces but are typically limited to a small number of scenes, so environment diversity scales with acquisition and reconstruction effort. RoboSplat expands scene appearance through color transformations and image-mapped Gaussian planes \citep{yang2025novel}; mesh-based CASHER crowdsources real-scene reconstructions \citep{torne2024robot}. SplatWorlds instead uses generated worlds to scale environment diversity without per-scene real-world capture.

\subsection{Robot Data Synthesis}

Conventional simulators synthesize physics-grounded robot interaction data, but their rendered observations often exhibit a visual sim-to-real gap \citep{todorov2012mujoco,Xiang_2020_SAPIEN,mittal2023orbit,geng2025roboverse}. Visual augmentation methods diversify visual appearance while preserving the state--action labels of existing robot data \citep{chen2023genaug,yuan2025roboengine,fang2025rebot,liu2025robotransfer,wang2026robovip,ali2025world}. SplatWorlds decouples physics-grounded interactions from static environments, allowing each reusable interaction seed to be recomposed with multiple environments. This design makes environment diversity an independently scalable dimension.

\begin{figure*}[t]
    \centering
    \includegraphics[width=\textwidth]{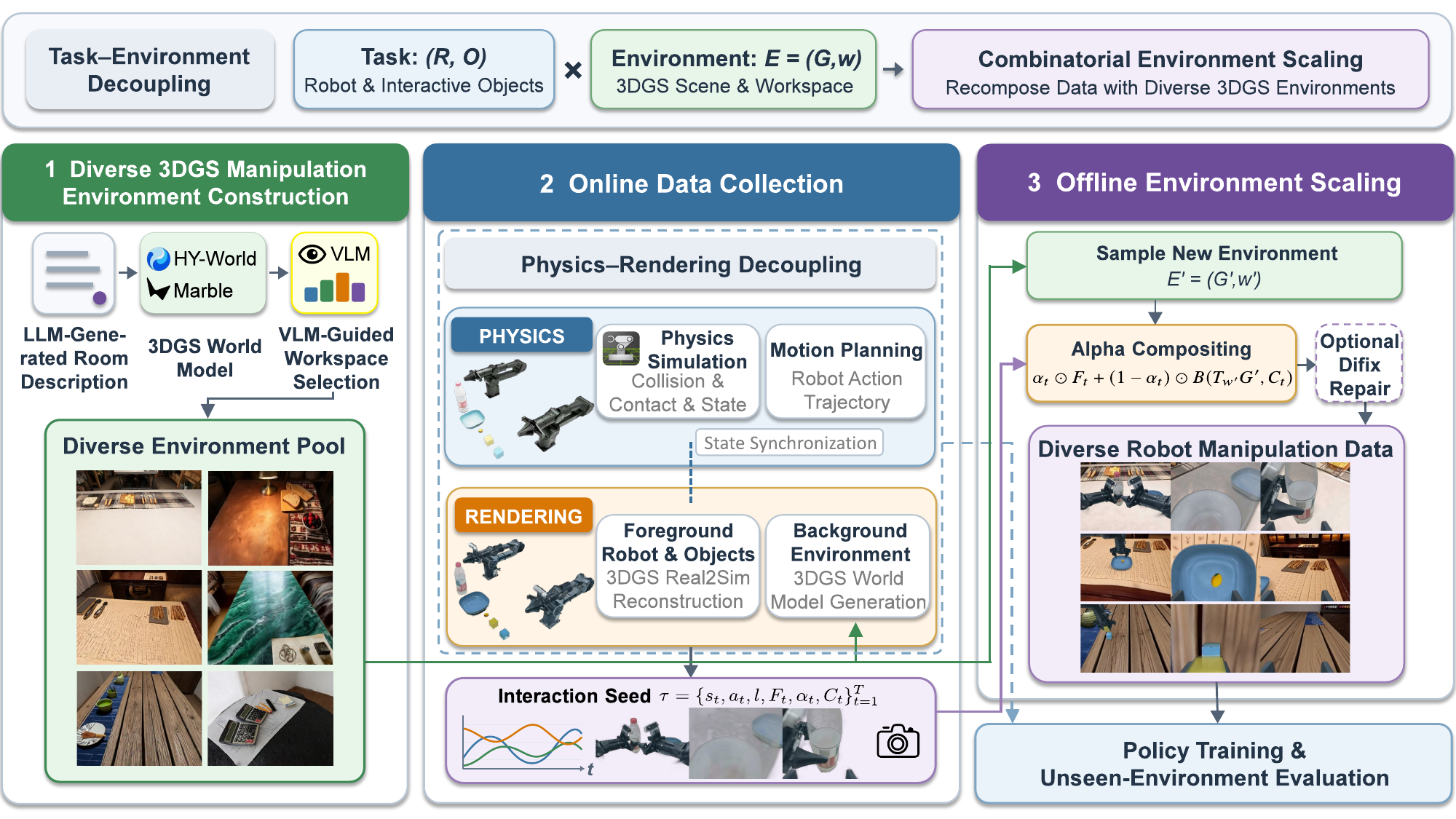}
    \caption{SplatWorlds method pipeline. The framework constructs diverse 3DGS manipulation environments, collects physics-grounded interaction seeds through decoupled simulation and rendering, and recomposes them with multiple environments offline. The same physics--rendering interface supports policy evaluation in unseen environments.}
    \label{fig:pipeline}
\end{figure*}

\section{Method}
\label{sec:method}

\subsection{Overview}
\label{sec:overview}

Our goal is to scale the environment diversity of robot manipulation data. We represent a length-$T$ manipulation trajectory collected in environment $E$ as
\begin{equation}
    d^E=\{s_t,I_t^E,a_t,l\}_{t=1}^{T},
    \label{eq:manipulation-data}
\end{equation}
where $s_t$ is the robot proprioceptive state, $a_t$ is the robot action in joint-position space, and $l$ is an optional language instruction that is constant within a trajectory. For a policy without language conditioning, $l=\emptyset$. With $V$ cameras, the visual observation is $I_t^E=\{I_t^{E,v}\}_{v=1}^{V}$.

SplatWorlds decouples dynamic robot--object interactions from static visual environments. A manipulation instance contains a robot embodiment $R$, task-relevant interactive objects $O$, and a static manipulation environment $E=(G,w)$, where $G$ is a 3DGS scene and $w$ specifies a robot workspace. Since $(R,O)$ is represented independently of $E$, the same task interaction can be combined with different environments.

We further decouple physical simulation from visual rendering. Isaac Sim \citep{nvidia2026isaacsim} computes robot and object dynamics, collisions, and contacts, while a 3DGS renderer produces observations from the synchronized physical state. The visual 3DGS background does not affect robot--object dynamics, allowing an executed trajectory to be reused across different visual environments.

Figure~\ref{fig:pipeline} summarizes the three stages. First, a 3DGS world model generates diverse scenes, from which we identify valid workspaces to form a reusable robot manipulation environment pool (Section~\ref{sec:environment-construction}). Second, motion planning and physics simulation produce successful online trajectories, which are stored as reusable interaction seeds (Section~\ref{sec:online-collection}). Third, background re-rendering and foreground compositing combine each seed with additional environments, optionally followed by diffusion-based artifact repair (Section~\ref{sec:offline-scaling}). The collected data are used to train robot manipulation policies, while the online environment also supports policy evaluation in unseen environments.

\subsection{Diverse 3DGS Manipulation Environments}
\label{sec:environment-construction}

3DGS world models generate visually realistic scenes, but their outputs do not directly provide the scene information needed for robot manipulation. We therefore convert generated 3DGS scenes into reusable robot manipulation environments through workspace selection and alignment.

\paragraph{Diverse scene generation.}
We use a large language model to construct an attribute library spanning room type, table appearance, object layout, and lighting. Randomly sampled attributes are consolidated into manipulation-oriented prompts by Qwen3-VL-8B-Instruct \citep{bai2025qwen3vl}. Qwen-Image-2512 \citep{wu2025qwenimage} generates a reference image, and HY-World~2.0 \citep{hyworld2026} generates a panorama and corresponding 3DGS scene conditioned on the text prompt and reference image. Unlike one-off video synthesis, each output is a persistent scene that can be reused across tasks and interaction seeds.

\paragraph{VLM-guided workspace selection.}
For each scene, we construct a point cloud from Gaussian centers and color features and apply Utonia \citep{zhang2026utonia} for semantic segmentation. We cluster table points into instances and use RANSAC \citep{fischler1981random} to estimate approximately horizontal support planes. Each table edge defines a candidate working side, with the direction from its midpoint to the table center defining the working direction. The support plane and working direction jointly specify a candidate workspace.

Geometric validity alone is insufficient because generated tabletops may be blurry, incomplete, or obstructed. We place a virtual camera above each candidate side, orient it toward the table center, and render the corresponding view. Qwen3-VL scores rendering clarity, visual richness, usable manipulation space, and tabletop visibility. For each accepted workspace, we store its center, normal, and working side; these parameters determine the rigid transform from the scene frame to a canonical robot frame.

\paragraph{Reusable environment pool.}
We define an environment as a 3DGS scene--workspace pair $E=(G,w)$. A single scene may yield several environments because it can contain multiple tables and valid working directions. Applying the pipeline to 500 generated scenes produces 1,116 manipulation environments, which constitute SplatWorlds-1K and support online collection and offline scaling for policy training.

\subsection{Online Data Collection}
\label{sec:online-collection}

The online stage collects physics-grounded manipulation trajectories through motion planning and physics simulation. Successful trajectories are stored as reusable interaction seeds. Each seed retains the state--action labels and the foreground and camera information required for offline recomposition.

\paragraph{Decoupled physical and visual representations.}
We construct aligned physical and visual representations for $R$, $O$, and $E$. The robot uses a URDF for physics and a Real2Sim-reconstructed 3DGS for rendering. Robot Gaussians are assigned to links by spatial proximity and transformed using the current link poses. Each object is represented by an aligned 3DGS for rendering and a mesh for collision and contact. The mesh may come from single-image 3D generation, such as SAM-3D-Objects \citep{chen2025sam}, a real-world reconstruction tool, such as KIRI Engine \citep{kiriengine2026}, or a matched CAD model. The environment uses a background 3DGS for rendering and a simplified collision plane for object placement and tabletop contact. A shared coordinate system keeps all representations aligned.

\paragraph{Physics simulation and motion planning.}
For online collection, we fix the robot base and sample $E=(G,w)$ from the environment pool. The transform $T_w$ aligns $G$ so that the selected tabletop lies in the canonical manipulation region and faces the robot. Task objects are placed on the corresponding collision plane. We use cuRobo \citep{sundaralingam2023curobo} to plan joint trajectories for each motion stage and execute them in Isaac Sim. At every simulation step, Isaac Sim resolves physical interaction, while the renderer updates the object and robot-link Gaussians from the same state to produce synchronized multi-view images. Consequently, action sequences arise from physical execution rather than video prediction. At evaluation time, the policy replaces the motion planner and interacts with the environment through the same physics--rendering interface in closed loop.

\paragraph{Reusable interaction seeds.}
For every successful trajectory, we record $s_t$, $a_t$, the optional instruction $l$, the rendered robot--object foreground $F_t$, its soft alpha matte $\alpha_t$, and camera parameters $C_t$. The resulting seed is
\begin{equation}
    \tau=\{s_t,a_t,l,F_t,\alpha_t,C_t\}_{t=1}^{T}.
    \label{eq:interaction-seed}
\end{equation}
The recorded states and actions provide state--action labels, and the optional language instruction provides language conditioning. The foreground renderings, alpha mattes, and camera parameters enable offline recomposition.

\subsection{Offline Environment Scaling}
\label{sec:offline-scaling}

By recomposing reusable interaction seeds with independently generated 3DGS environments, SplatWorlds scales environment diversity offline at low marginal cost without rerunning physics simulation.

\paragraph{Environment recomposition.}
Given an interaction seed $\tau$, we sample a new environment $E'=(G',w')$ and use its workspace transform $T_{w'}$ to align $G'$ with the canonical robot frame. For every time step, we render the background $B(T_{w'}G',C_t)$ using the saved camera parameters and composite it with the robot--object foreground:
\begin{equation}
    I_t^{E'}=\alpha_t\odot F_t+(1-\alpha_t)\odot
    B\!\left(T_{w'}G',C_t\right),
    \label{eq:recomposition}
\end{equation}
where $B(\cdot)$ denotes 3DGS rendering and $\odot$ denotes element-wise multiplication. This produces
\begin{equation}
    d^{E'}=\{s_t,I_t^{E'},a_t,l\}_{t=1}^{T}.
    \label{eq:recomposed-data}
\end{equation}
Thus, recomposition preserves the state--action labels and foreground robot--object interaction while changing only the background visual environment. Rendering background views from the same aligned 3DGS scene with the saved camera parameters preserves their multi-view geometric consistency. The marginal cost consists of scene alignment, background rendering, and foreground compositing.

\begin{figure*}[!t]
    \centering
    \includegraphics[width=0.90\textwidth]{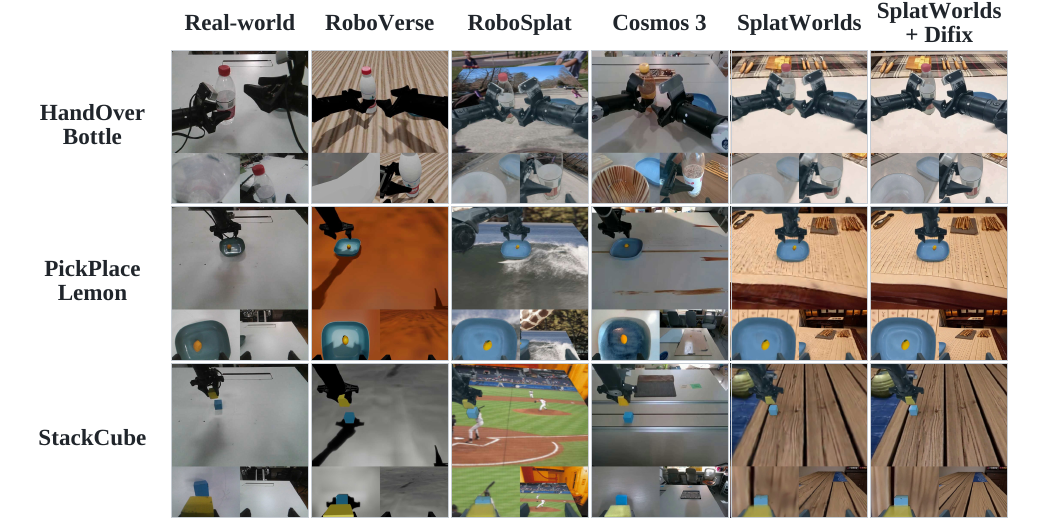}
    \caption{Qualitative comparison of real robot data and synthetic data generated by different methods. Rows correspond to tasks and columns to data sources. Each cell contains one head-camera view (top) and two wrist-camera views (bottom).}
    \label{fig:data-comparison}
\end{figure*}

\paragraph{Optional artifact repair.}
Generated 3DGS scenes can contain broken textures or floating structures. We optionally apply the single-step diffusion enhancer Difix \citep{wu2025difix} to the final RGB frames to repair rendering artifacts. This post-processing modifies only the RGB observations, leaving the state--action labels unchanged.

\section{Experiments}
\label{sec:experiments}

% Our experiments address three questions: (1) How efficiently does offline recomposition scale data generation across environments? (2) Under a fixed trajectory budget, how does environment diversity affect policy generalization across unseen environment sources? (3) Can SplatWorlds-generated data improve real-world manipulation?

\subsection{Experimental Setup}
\label{sec:setup}

\paragraph{Tasks and data.}
We evaluate three tasks both in simulation and on the real AgileX Cobot Magic dual-arm robot. We use the following task abbreviations throughout the paper; each item also gives the fixed language instruction provided to $\pi_{0.5}$:
\begin{itemize}
    \item \textbf{HandOverBottle (HO):} ``Pick the bottle with left hand, hand it to right hand, and then place it to the left of the plate.''
    \item \textbf{PickPlaceLemon (PP):} ``Pick the lemon and place it on the plate.''
    \item \textbf{StackCube (SC):} ``Pick the yellow cube and stack it on the blue cube.''
\end{itemize}
For each task, we collect 500 successful online trajectories as interaction seeds, with objects and camera poses randomized for each trajectory. Offline recomposition expands these seeds to 1,000 training trajectories. To isolate the effect of environment diversity, we hold the training set size fixed at 1,000 trajectories per task and vary only the number of training environments among 1, 10, 100, 500, and 1,000.

\paragraph{Policies.}
We train each of the following policies on data from all three tasks: the visuomotor policy ACT \citep{zhao2023learning} and the VLA policy $\pi_{0.5}$ \citep{intelligence2025pi_}. Both observe RGB streams from one head camera and two wrist cameras, together with robot proprioception; ACT receives neither language nor a task identifier and distinguishes tasks from visual observations. Both use a batch size 16 and 50-step action chunks; ACT trains for 1,000 epochs and $\pi_{0.5}$ for 40,000 steps.

\paragraph{Baselines.}
Figure~\ref{fig:data-comparison} qualitatively compares real robot data with synthetic data from all methods. RoboVerse \citep{geng2025roboverse} uses ray-traced rendering in Isaac Sim with randomized tabletop materials. RoboSplat \citep{yang2025novel} maps COCO images \citep{lin2014microsoft} onto 3D Gaussian planes for the tabletop and surrounding scene. RoboSplat and SplatWorlds use identical interaction seeds. 
Cosmos~3 \citep{nvidia2026cosmos3} is a 2D world model that supports video generation with multiple conditioning modalities. Using a visual-transfer setup analogous to Cosmos-Transfer2.5 \citep{ali2025world}, we apply Cosmos~3 to online-collected videos to generate corresponding videos with new scene appearances while retaining the original state--action labels.

\paragraph{Benchmark.}
SplatWorlds-Benchmark covers four unseen environment sources: 50 held-out HY-World~2.0 scenes (SplatWorlds-unseen), 10 Marble scenes \citep{marble2025}, 50 InteriorGS scenes \citep{InteriorGS2025}, and 5 Real2Sim reconstructions. For evaluation, we use 10 environments from each of the first three sources and all 5 Real2Sim environments, running 10 and 20 trials per environment, respectively. This yields 100 episodes per task and source for each policy, with randomized initial object poses. We report success rates and their equal-weight averages; training and evaluation share neither 3DGS scenes nor workspaces.

\subsection{Data Generation Efficiency}
\label{sec:efficiency}

Table~\ref{tab:efficiency} reports throughput-based wall-clock costs for each pipeline stage and baseline.

\begin{table}[t]
\centering
\setlength{\tabcolsep}{3pt}
{\small
\begin{tabular}{@{}llr@{}}
\toprule
\textbf{Method} & \textbf{Configuration} & \textbf{Cost} \\
\midrule
Real world & Human teleoperation & 33.4 s/sample \\
HY-World~2.0 & $1\times$ H20 & 6,175.2 s/scene \\
Cosmos~3 & $1\times$ H20 & 6,645.6 s/sample \\
SplatWorlds (online) & $1\times$ RTX 3090, 3 proc. & 44.8 s/sample \\
SplatWorlds (offline) & $1\times$ RTX 3090, 8 proc. & 6.0 s/sample \\
SplatWorlds (offline) & $1\times$ H20, 8 proc. & 3.2 s/sample \\
SplatWorlds + Difix & $1\times$ RTX 3090 & 345.6 s/sample \\
SplatWorlds + Difix & $1\times$ H20 & 204.6 s/sample \\
\bottomrule
\end{tabular}
}
\caption{Average throughput-based wall-clock costs under the listed configurations. Scene generation is a one-time cost; all other entries are marginal per-sample costs. Difix includes offline recomposition and repair; Proc. denotes parallel processes used to improve GPU utilization.}
\label{tab:efficiency}
\end{table}

On H20, offline recomposition costs 3.2 s/sample ($2{,}076.8\times$ faster than Cosmos~3), or 204.6 s/sample with Difix ($32.5\times$). The corresponding marginal speedups on RTX~3090 are $1{,}107.6\times$ and $19.2\times$. Online collection uses RTX~3090 because H20 lacks RT cores required by our Isaac Sim configuration. For $N_s$ scenes, $N_o$ online seeds, and $N_f$ offline samples, the amortized end-to-end cost is
\begin{equation}
    \bar C_{\mathrm{gen}}=\frac{N_sC_{\mathrm{scene}}+N_oC_{\mathrm{online}}+
    N_fC_{\mathrm{offline}}}{N_f}.
    \label{eq:cost}
\end{equation}
For $(N_s,N_o,N_f)=(500,1{,}500,3{,}000)$, H20 scene generation and offline recomposition with RTX~3090 online collection cost 1,054.8 s/sample without Difix. Cosmos~3 costs 6,690.4 s/sample (6,645.6 for video generation and 44.8 for online collection), yielding a $6.3\times$ end-to-end speedup. For fixed $N_s,N_o$, $\bar C_{\mathrm{gen}}$ approaches $C_{\mathrm{offline}}$ as $N_f$ increases.

\begin{figure}[t]
\centering
\includegraphics[width=\columnwidth]{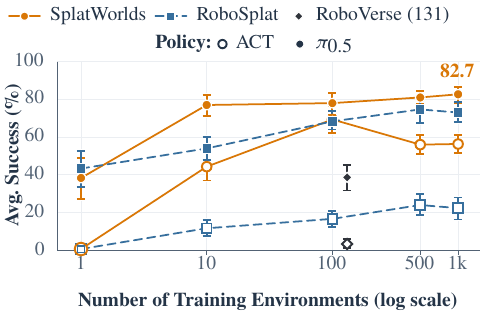}
\caption{Environment-diversity scaling with 1,000 trajectories per task. Task-average success on SplatWorlds-unseen (100 episodes/task); RoboVerse uses 131 fixed tabletop materials. Error bars: 95\% bootstrap CIs.}
\label{fig:scaling}
\end{figure}

\subsection{Scaling with Environment Diversity}
\label{sec:scaling}

We first evaluate on held-out SplatWorlds-unseen environments. Figure~\ref{fig:scaling} and Tables~\ref{tab:task-scaling-act} and~\ref{tab:task-scaling-pi} report task-average and task-specific success rates. Environment counts denote $(G,w)$ pairs for SplatWorlds, scene-appearance configurations for RoboSplat, and tabletop materials for RoboVerse; RoboVerse's 131 fixed materials serve as a reference.

\begin{table}[!t]
\centering
\setlength{\tabcolsep}{6pt}
{\small
\begin{tabular}{@{}lccccc@{}}
\toprule
\textbf{Method} & \textbf{\# Envs.} & \textbf{HO} & \textbf{PP} & \textbf{SC} & \textbf{Avg.} \\
\midrule
RoboVerse & 131 & 0.0 & 10.0 & 0.0 & 3.3 \\
\midrule
\multirow{5}{*}{RoboSplat} & 1 & 0.0 & 2.0 & 0.0 & 0.7 \\
& 10 & 28.0 & 3.0 & 4.0 & 11.7 \\
& 100 & 36.0 & 12.0 & 2.0 & 16.7 \\
& 500 & 27.0 & 22.0 & 23.0 & 24.0 \\
& 1,000 & 23.0 & 8.0 & 36.0 & 22.3 \\
\midrule
\multirow{5}{*}{SplatWorlds} & 1 & 0.0 & 2.0 & 0.0 & 0.7 \\
& 10 & 38.0 & 42.0 & 53.0 & 44.3 \\
& 100 & \textbf{74.0} & \textbf{71.0} & 63.0 & \textbf{69.3} \\
& 500 & 73.0 & 26.0 & \textbf{69.0} & 56.0 \\
& 1,000 & 69.0 & 44.0 & 56.0 & 56.3 \\
\bottomrule
\end{tabular}
}
\caption{ACT success rates (\%) on SplatWorlds-unseen (100 episodes/task). Column maxima are bold.}
\label{tab:task-scaling-act}
\end{table}

\begin{table}[!t]
\centering
\setlength{\tabcolsep}{6pt}
{\small
\begin{tabular}{@{}lccccc@{}}
\toprule
\textbf{Method} & \textbf{\# Envs.} & \textbf{HO} & \textbf{PP} & \textbf{SC} & \textbf{Avg.} \\
\midrule
RoboVerse & 131 & 22.0 & 41.0 & 53.0 & 38.7 \\
\midrule
\multirow{5}{*}{RoboSplat} & 1 & 34.0 & 52.0 & 44.0 & 43.3 \\
& 10 & 59.0 & 44.0 & 59.0 & 54.0 \\
& 100 & 66.0 & 58.0 & 81.0 & 68.3 \\
& 500 & \textbf{78.0} & 65.0 & 81.0 & 74.7 \\
& 1,000 & 76.0 & 56.0 & 87.0 & 73.0 \\
\midrule
\multirow{5}{*}{SplatWorlds} & 1 & 44.0 & 38.0 & 33.0 & 38.3 \\
& 10 & 74.0 & 76.0 & 81.0 & 77.0 \\
& 100 & 63.0 & 82.0 & 89.0 & 78.0 \\
& 500 & 68.0 & 83.0 & \textbf{92.0} & 81.0 \\
& 1,000 & 74.0 & \textbf{87.0} & 87.0 & \textbf{82.7} \\
\bottomrule
\end{tabular}
}
\caption{$\pi_{0.5}$ success rates (\%) on SplatWorlds-unseen (100 episodes/task). Column maxima are bold.}
\label{tab:task-scaling-pi}
\end{table}

For ACT, SplatWorlds improves from 0.7\% with one environment to 69.3\% with 100 and outperforms RoboSplat by 32.0--52.6 percentage points across matched counts from 10 to 1,000. Beyond 100 environments, ACT performance declines, possibly reflecting reduced per-environment data density under the fixed trajectory budget.

For $\pi_{0.5}$, gains from increased environment diversity are more consistent: SplatWorlds improves from 38.3\% with one environment to 82.7\% with 1,000 and outperforms RoboSplat at every matched count from 10 to 1,000. At 1,000 environments, it leads by 9.7 percentage points. Unlike ACT, $\pi_{0.5}$ continues to improve as the environment count increases under the fixed trajectory budget, suggesting that the trade-off between environment diversity and per-environment supervision is policy-dependent.

\subsection{Cross-Source Generalization}
\label{sec:cross-source}

We further evaluate ACT and $\pi_{0.5}$ on Marble, InteriorGS, and Real2Sim without target-source training (Table~\ref{tab:cross-source}). SplatWorlds and RoboSplat use matched environment counts (ACT: 100/500; $\pi_{0.5}$: 500/1,000), with RoboVerse as a reference.

\begin{table*}[t]
\centering
{\small
\setlength{\tabcolsep}{1.5pt}
\begin{tabular*}{\textwidth}{@{\extracolsep{\fill}}lcccccc@{\hspace{12pt}}lcccccc@{}}
\toprule
\multicolumn{7}{c}{\textbf{ACT}} & \multicolumn{7}{c}{$\boldsymbol{\pi}_{0.5}$} \\
\cmidrule(lr){1-7} \cmidrule(lr){8-14}
\textbf{Method} & \textbf{\# Envs.} & \textbf{SW-U} & \textbf{Marble} & \textbf{InteriorGS} & \textbf{R2S} & \textbf{Avg.} &
\textbf{Method} & \textbf{\# Envs.} & \textbf{SW-U} & \textbf{Marble} & \textbf{InteriorGS} & \textbf{R2S} & \textbf{Avg.} \\
\midrule
RoboVerse & 131 & 3.3 & 1.7 & 1.3 & 3.3 & 2.4 & RoboVerse & 131 & 38.7 & 55.0 & 43.7 & 49.0 & 46.6 \\
\midrule
\multirow{2}{*}{RoboSplat} & 100 & 16.7 & 16.0 & 12.7 & 10.3 & 13.9 & \multirow{2}{*}{RoboSplat} & 500 & 74.7 & 70.3 & 70.3 & 74.3 & 72.4 \\
& 500 & 24.0 & 24.7 & 17.7 & 12.3 & 19.7 & & 1,000 & 73.0 & 68.3 & 73.3 & 73.3 & 72.0 \\
\midrule
\multirow{2}{*}{SplatWorlds} & 100 & \textbf{69.3} & \textbf{69.0} & \textbf{70.0} & \textbf{59.3} & \textbf{66.9} & \multirow{2}{*}{SplatWorlds} & 500 & 81.0 & 84.7 & 79.3 & 77.0 & 80.5 \\
& 500 & 56.0 & 58.3 & 52.0 & 54.7 & 55.3 & & 1,000 & \textbf{82.7} & \textbf{85.3} & \textbf{80.0} & \textbf{82.7} & \textbf{82.7} \\
\bottomrule
\end{tabular*}
}
\caption{Cross-source task-average success rates (\%). SW-U: SplatWorlds-unseen; R2S: Real2Sim.}
\label{tab:cross-source}
\end{table*}

Across Marble, InteriorGS, and Real2Sim, SplatWorlds outperforms the matched RoboSplat settings for both policies. For ACT, it improves every cross-source target by at least 33.6 percentage points at the matched 100- and 500-environment settings. With 1,000 environments, $\pi_{0.5}$ averages 82.7\% over the three cross-source targets and improves each by at least 6.7 percentage points.

These gains across unseen environment sources demonstrate that policies trained with SplatWorlds generalize beyond the SplatWorlds-1K training distribution.
\subsection{Comparison with 2D World Model}
\label{sec:2d-comparison}

Given the high generation cost of Cosmos~3, both methods use 50 environments and 50 interaction seeds per task to generate 50 training trajectories per task. We train two $\pi_{0.5}$ policies on data generated by Cosmos~3 and SplatWorlds + Difix, respectively, and evaluate them on SplatWorlds-unseen, Marble, InteriorGS, and Real2Sim (Table~\ref{tab:2d-comparison}). SplatWorlds + Difix raises the four-source average success rate from 49.1\% to 55.8\%, a gain of 6.7 percentage points. It outperforms Cosmos~3 on the first three sources and matches it on Real2Sim. Despite the additional Difix repair, it retains a $32.5\times$ marginal generation speedup over Cosmos~3 on H20 (Table~\ref{tab:efficiency}).

\begin{table}[t]
\centering
\setlength{\tabcolsep}{3pt}
{\small
\begin{tabular}{@{}cccccc@{}}
\toprule
\textbf{Method} & \textbf{SW-U} & \textbf{Marble} & \textbf{InteriorGS} & \textbf{R2S} & \textbf{Avg.} \\
\midrule
Cosmos~3 & 36.7 & 53.3 & 50.0 & \textbf{56.3} & 49.1 \\
SplatWorlds + Difix & \textbf{51.3} & \textbf{58.7} & \textbf{57.0} & \textbf{56.3} & \textbf{55.8} \\
\bottomrule
\end{tabular}
}
\caption{Three-task average success rates (\%) of $\pi_{0.5}$ with 50 trajectories per task. SW-U: SplatWorlds-unseen; R2S: Real2Sim.}
\label{tab:2d-comparison}
\end{table}

\subsection{Real-World Evaluation}
\label{sec:real-world}

\begin{figure}[t]
    \centering
    \includegraphics[width=\columnwidth]{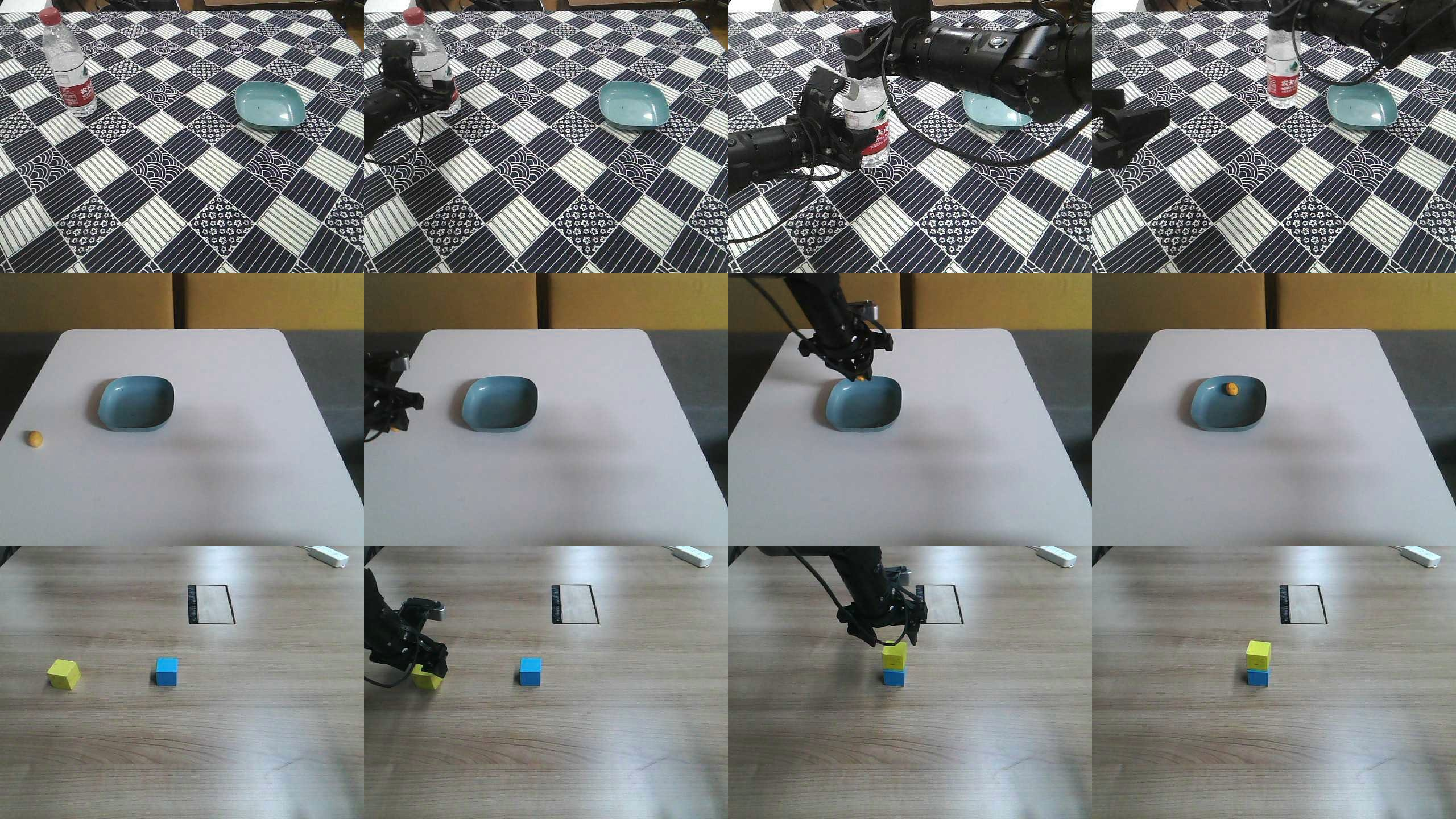}
    \caption{Real + SplatWorlds-trained $\pi_{0.5}$ rollouts in unseen real environments. Rows: HO, PP, and SC; time proceeds left to right.}
    \label{fig:real-eval}
\end{figure}

We evaluate $\pi_{0.5}$ in three unseen real environments (Figure~\ref{fig:real-eval}). For each training configuration, we conduct 10 rollouts per environment and task (30 per task). Scores of 3, 2, 1, and 0 denote first-attempt success, retry success, partial completion, and failure; scores of at least 2 count as success.

We compare Real (50 real trajectories per task), the synthetic-only settings RoboSplat and SplatWorlds (1,000 synthetic trajectories per task; zero-shot Sim2Real), and the hybrid settings Real + RoboSplat and Real + SplatWorlds (50 real and 900 synthetic trajectories per task, sampled at a $1{:}9$ ratio). Table~\ref{tab:real-world} reports the corresponding success rates and mean scores.

\begin{table}[!t]
\centering
\setlength{\tabcolsep}{1.5pt}
{\small
\begin{tabular*}{\columnwidth}{@{\extracolsep{\fill}}cr@{\hspace{0.40em}/}lr@{\hspace{0.40em}/}lr@{\hspace{0.40em}/}lr@{\hspace{0.40em}/}l@{}}
\toprule
\textbf{Method} & \multicolumn{2}{c}{\textbf{HO}} & \multicolumn{2}{c}{\textbf{PP}} & \multicolumn{2}{c}{\textbf{SC}} & \multicolumn{2}{c}{\textbf{Avg.}} \\
\midrule
Real & 73.3 & 2.40 & 80.0 & 2.33 & 63.3 & 1.90 & 72.2 & 2.21 \\
RoboSplat & 0.0 & 0.60 & 36.7 & 1.50 & 0.0 & 0.90 & 12.2 & 1.00 \\
SplatWorlds & 0.0 & 0.80 & 56.7 & 1.93 & 0.0 & 0.97 & 18.9 & 1.23 \\
Real + RS & 63.3 & 2.27 & 93.3 & 2.53 & 76.7 & 2.47 & 77.8 & 2.42 \\
Real + SW & \textbf{80.0} & \textbf{2.57} & \textbf{100.0} & \textbf{2.93} & \textbf{93.3} & \textbf{2.73} & \textbf{91.1} & \textbf{2.74} \\
\bottomrule
\end{tabular*}
}
\caption{Real-robot $\pi_{0.5}$ results in three unseen environments (10 rollouts/environment/task). Each cell reports success (\%) / mean score (0--3). RS: RoboSplat; SW: SplatWorlds.}
\label{tab:real-world}
\end{table}

Real + SplatWorlds raises the success rate from 72.2\% to 91.1\% and the mean score from 2.21 to 2.74. Real + RoboSplat achieves 77.8\% / 2.42. Synthetic-only zero-shot transfer remains limited: SplatWorlds outperforms RoboSplat (18.9\% / 1.23 versus 12.2\% / 1.00), but neither method succeeds on HandOverBottle or StackCube.

These synthetic-only failures likely reflect the physics sim-to-real gap: differences in physical properties and execution dynamics can cause pose errors and unstable contacts. In HandOverBottle, a vertical grasp offset can trigger inter-arm self-collision; in StackCube, release-height errors can cause premature drops. Overall, SplatWorlds provides scalable synthetic training data spanning diverse environments, complementing rather than replacing real demonstrations.

\section{Conclusion}

We introduced SplatWorlds, a robot data engine built on a 3DGS world model that decouples visual environments from robot--object interactions. Low-cost background re-rendering and foreground compositing reuse each interaction seed across diverse environments. Experiments show that environment diversity improves generalization for both visuomotor and vision--language--action policies and complements limited real demonstrations. Yet synthetic-only transfer remains limited by the physics sim-to-real gap.

\section*{Acknowledgments}

This work was supported by the National Natural Science Foundation of China (62572194, 62472178, 62376244) and the Shanghai Frontiers Science Center of Molecule Intelligent Syntheses. This article was also supported by the Key Technology Research and Development Program Project of the Shanghai Science and Technology Commission under Grants (25511107200, 25511102400).

\bibliography{references}

% Supplementary material starts on a fresh page after the bibliography.
\clearpage
\setcounter{section}{0}
\renewcommand{\thesection}{\Alph{section}}
% Reproduce the AAAI title block with empty author and affiliation lines.
\twocolumn[%
  \vbox to \titlebox{%
    \hsize\textwidth
    \linewidth\hsize
    \vskip 0.625in minus 0.125in
    \centering
    {\LARGE\bf SplatWorlds: Scaling Visual Environment Diversity with 3D Gaussian Splatting World Model for Generalizable Robot Manipulation\\Supplementary Material \par}%
    \vskip 0.1in plus 0.5fil minus 0.05in
    \vskip .2em plus 0.25fil
    \vskip 1em plus 2fil
  }%
]
\section{Additional Method Details}
\label{sec:supp-method}

\subsection{Diverse 3DGS Scene Generation}
\label{sec:supp-scene-generation}

SplatWorlds generates persistent 3DGS scenes through a prompt-to-scene
pipeline. We use a structured attribute library spanning room type, table
appearance, object layout, and lighting. For each scene, we randomly sample one
entry from each category and insert the sampled attributes into a fixed
construction template.
Qwen3-VL-8B-Instruct consolidates them into a manipulation-oriented prompt,
Qwen-Image-2512 generates a reference image, and HY-World~2.0 generates a
panorama and corresponding 3DGS scene conditioned on the text prompt and
reference image. The details below follow this sequence from library entries
to generated scenes.

\begin{figure*}[t]
    \centering
    \setlength{\tabcolsep}{2pt}
    \begin{tabular}{ccc}
        \includegraphics[width=0.31\textwidth]{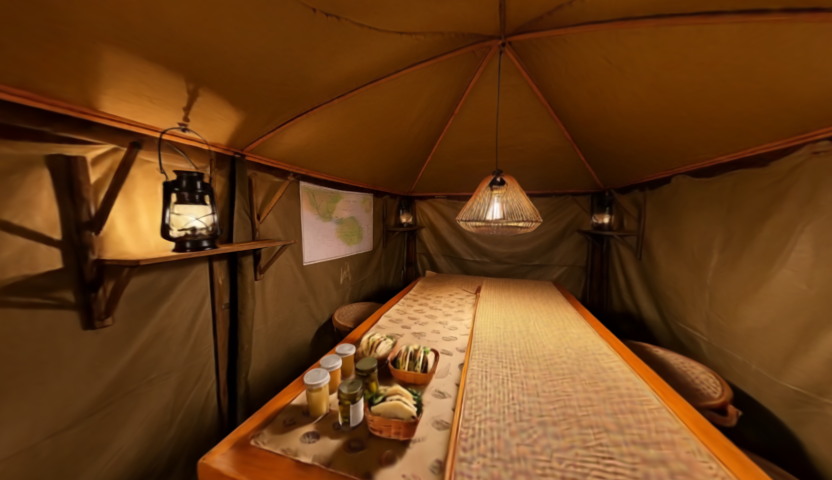} &
        \includegraphics[width=0.31\textwidth]{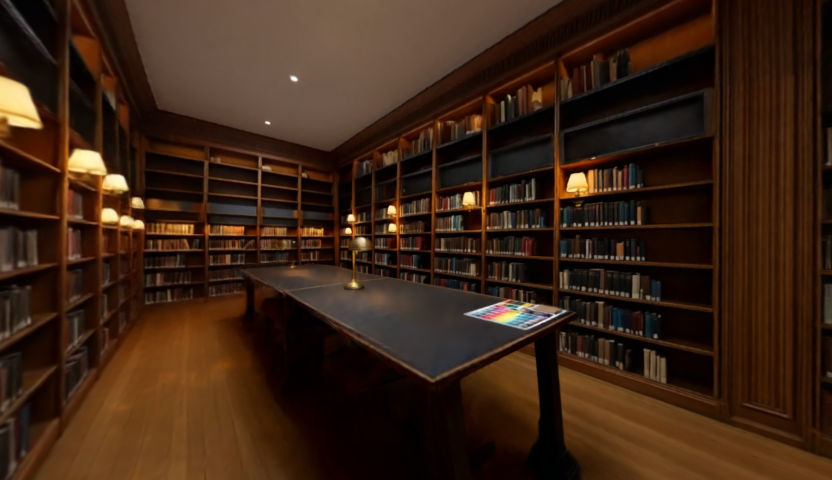} &
        \includegraphics[width=0.31\textwidth]{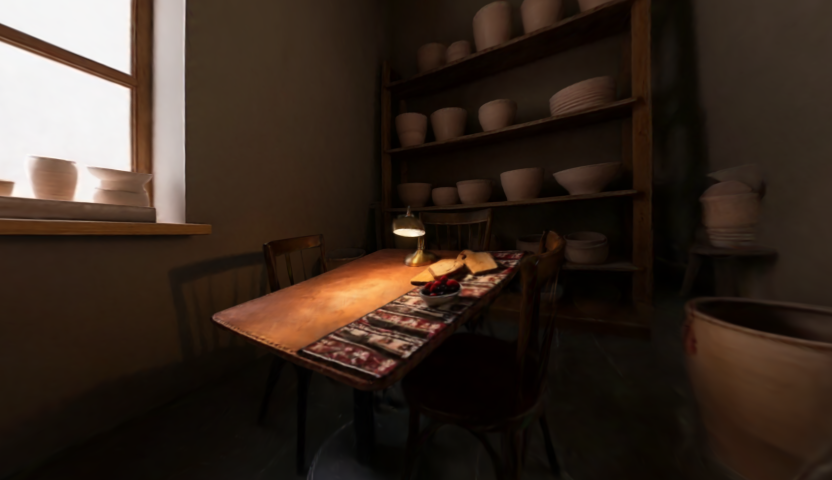} \\
        \includegraphics[width=0.31\textwidth]{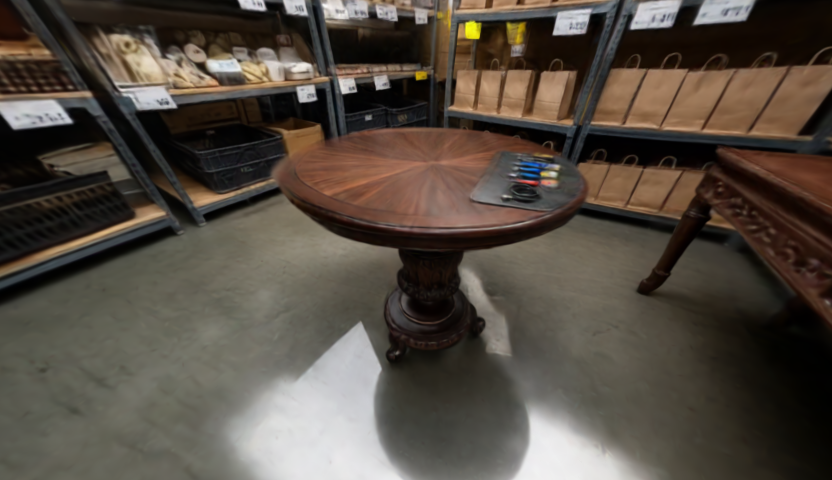} &
        \includegraphics[width=0.31\textwidth]{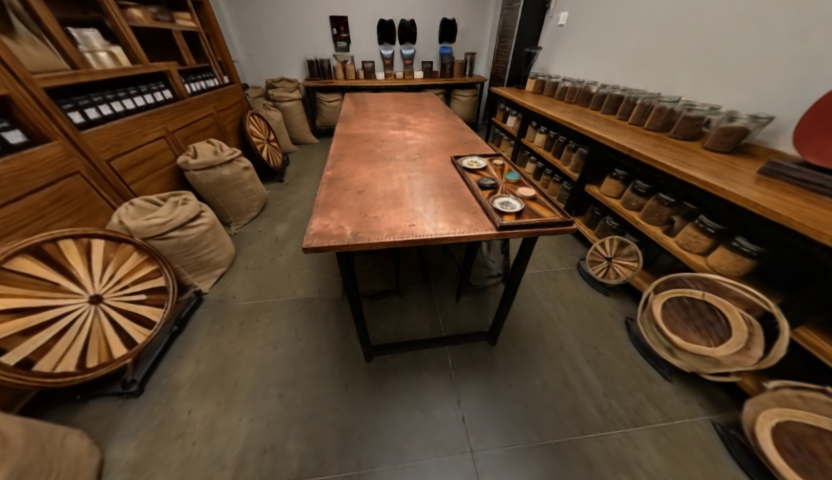} &
        \includegraphics[width=0.31\textwidth]{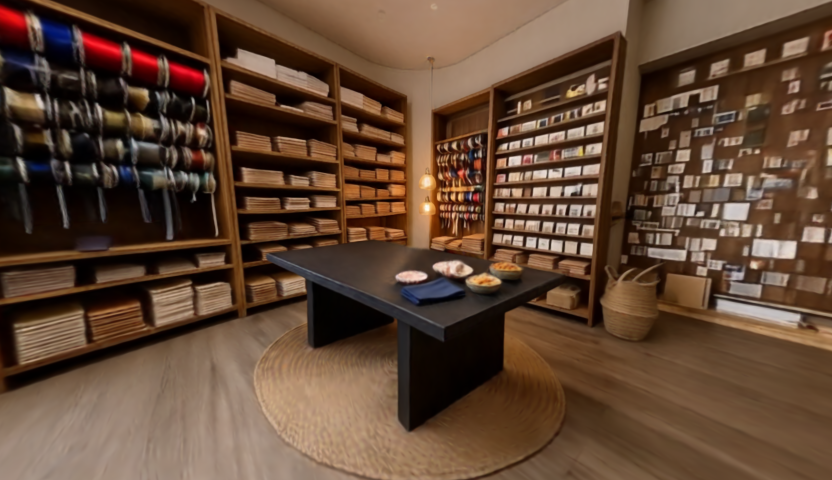} \\
        \includegraphics[width=0.31\textwidth]{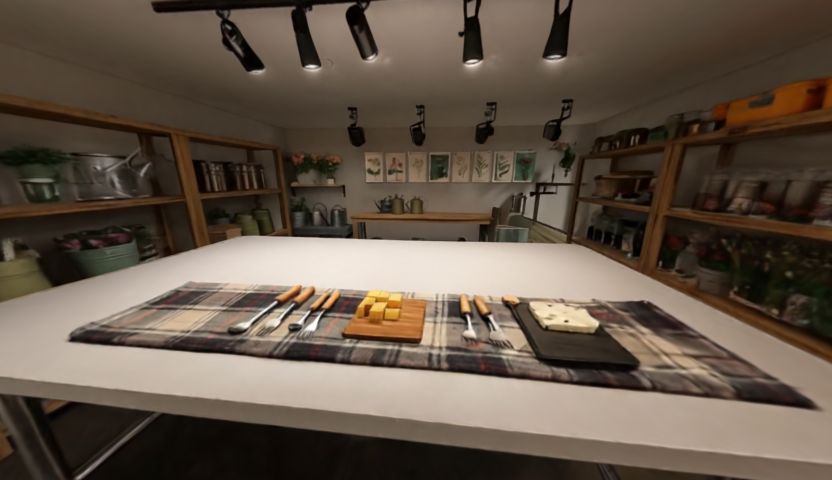} &
        \includegraphics[width=0.31\textwidth]{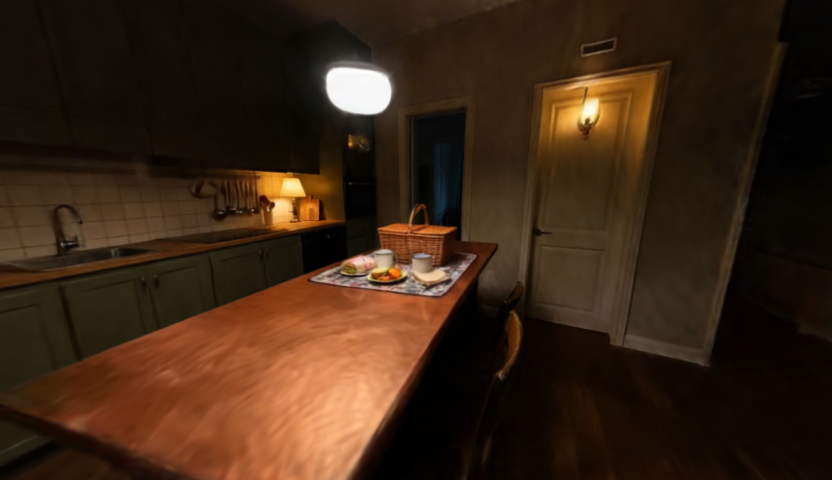} &
        \includegraphics[width=0.31\textwidth]{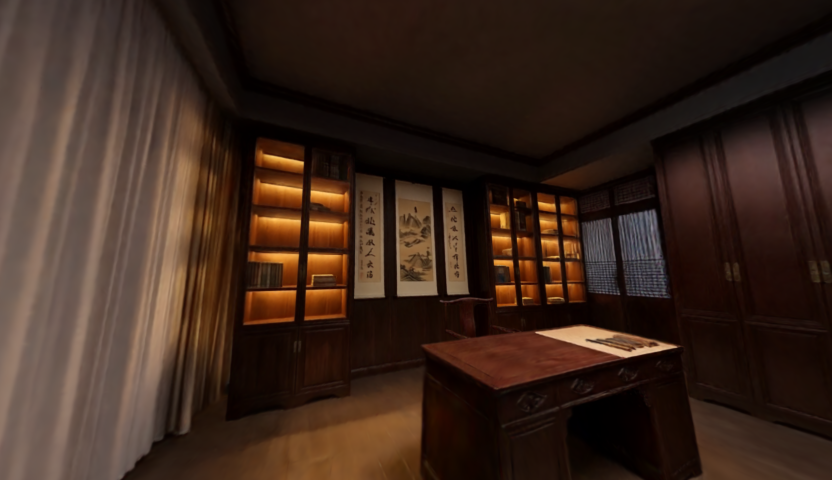}
    \end{tabular}
    \caption{Representative generated 3DGS scenes used to construct
    SplatWorlds-1K.
    The top row corresponds to prompts P1--P3 from left to right.}
    \label{fig:supp-scene-examples}
\end{figure*}

\begin{figure*}[t]
    \centering
    \setlength{\tabcolsep}{2pt}
    \begin{tabular}{cccc}
        \includegraphics[width=0.23\textwidth]{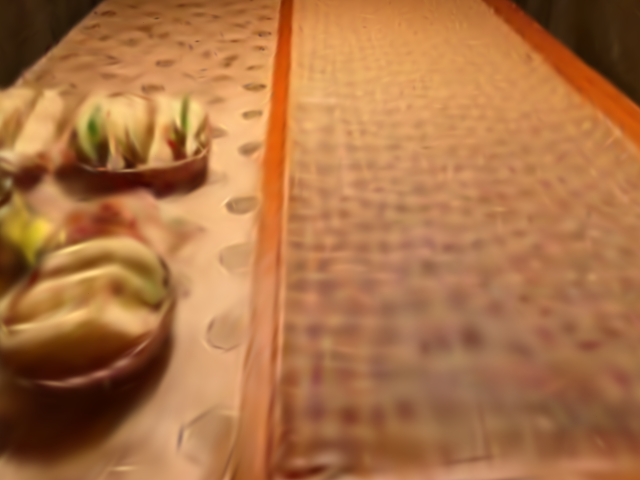} &
        \includegraphics[width=0.23\textwidth]{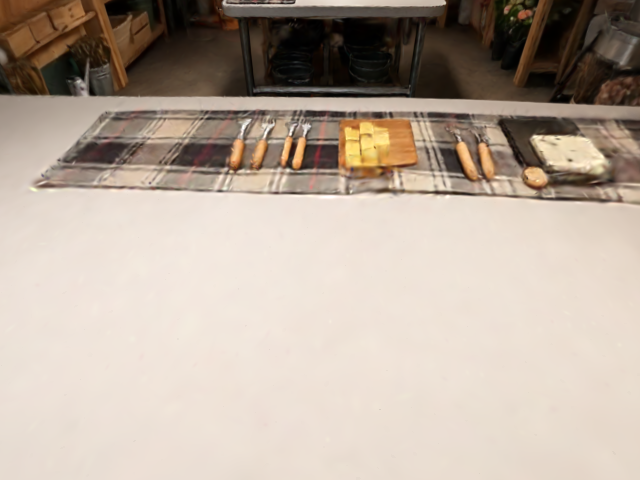} &
        \includegraphics[width=0.23\textwidth]{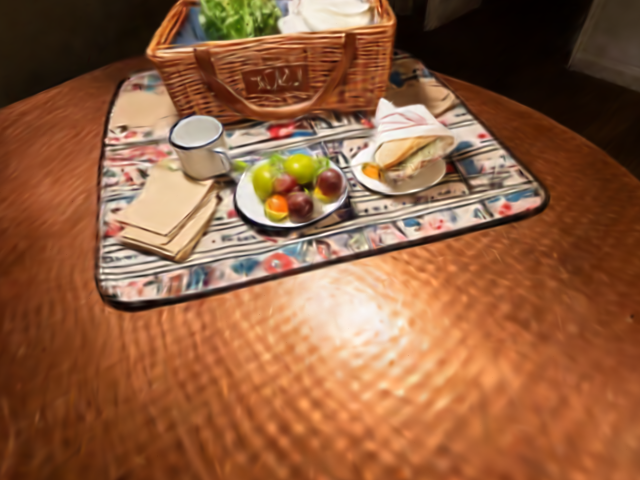} &
        \includegraphics[width=0.23\textwidth]{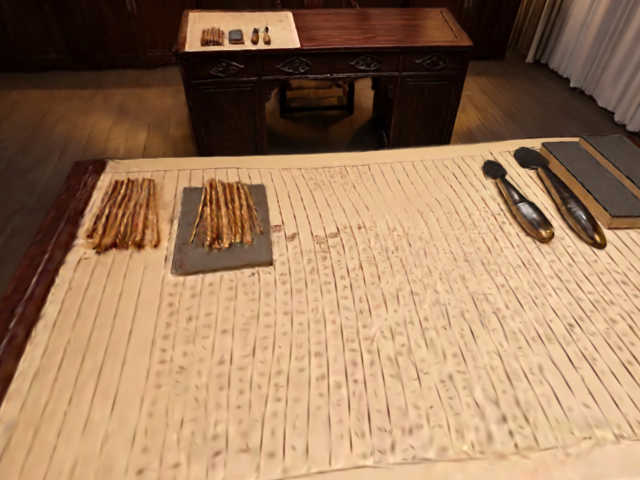} \\
        \footnotesize \textbf{Accepted}, $S=5.2$ &
        \footnotesize \textbf{Accepted}, $S=7.6$ &
        \footnotesize \textbf{Accepted}, $S=5.6$ &
        \footnotesize \textbf{Accepted}, $S=8.0$ \\
        \parbox{0.22\textwidth}{\centering\small Complete table and open workspace despite moderate blur.} &
        \parbox{0.22\textwidth}{\centering\small Complete, nearby table with a large open workspace.} &
        \parbox{0.22\textwidth}{\centering\small Complete table with usable space despite moderate blur.} &
        \parbox{0.22\textwidth}{\centering\small Large, nearby table with ample near-side workspace.} \\
        \includegraphics[width=0.23\textwidth]{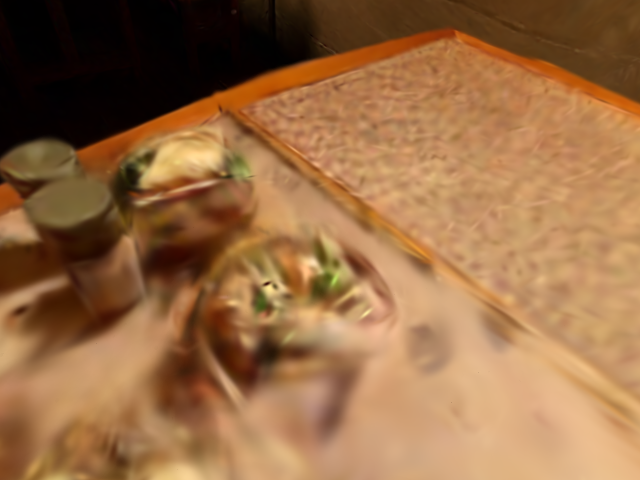} &
        \includegraphics[width=0.23\textwidth]{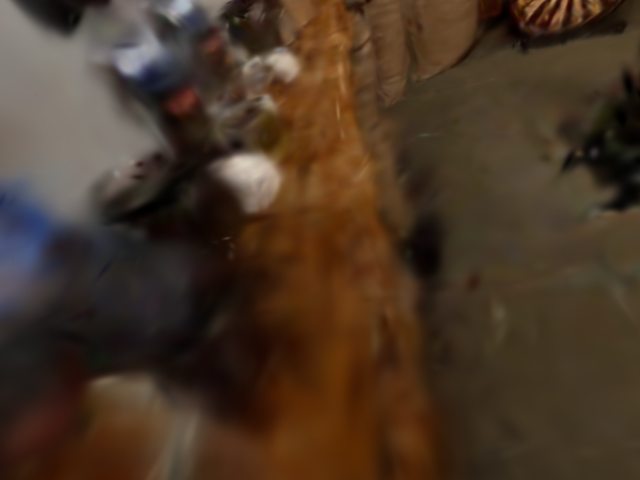} &
        \includegraphics[width=0.23\textwidth]{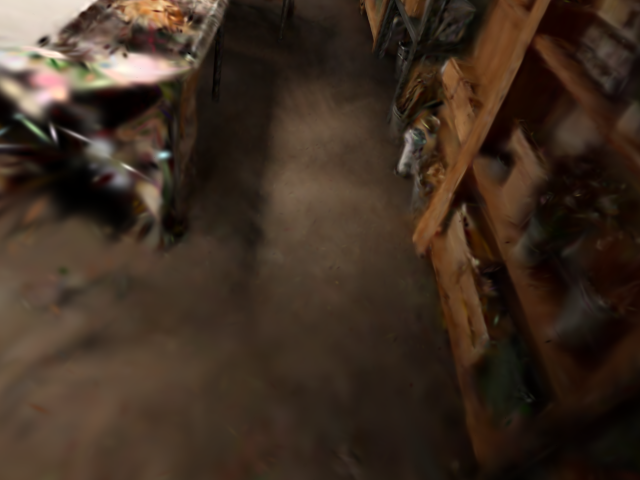} &
        \includegraphics[width=0.23\textwidth]{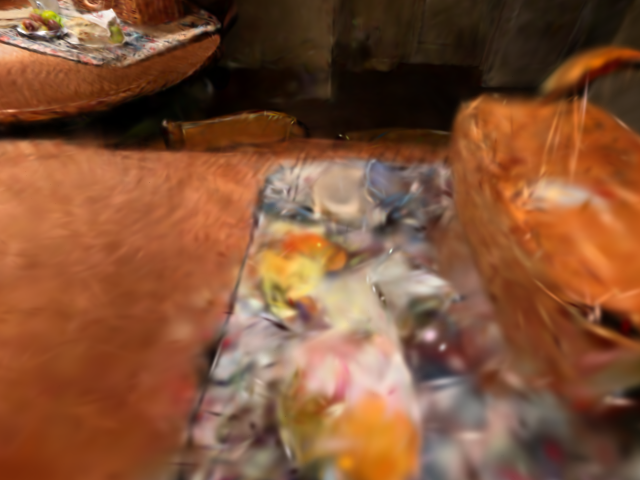} \\
        \footnotesize \textbf{Rejected}, $S=4.4$ &
        \footnotesize \textbf{Rejected}, $S=0.0$ &
        \footnotesize \textbf{Rejected}, $S=0.0$ &
        \footnotesize \textbf{Rejected}, $S=3.8$ \\
        \parbox{0.22\textwidth}{\centering\small Occupied tabletop and insufficient workspace.} &
        \parbox{0.22\textwidth}{\centering\small Severe blur with no complete usable tabletop.} &
        \parbox{0.22\textwidth}{\centering\small Off-target view with no usable tabletop.} &
        \parbox{0.22\textwidth}{\centering\small Blurred, cluttered table with restricted workspace.}
    \end{tabular}
    \caption{VLM-guided workspace selection examples. The top row contains four
    accepted candidates, and the bottom row contains four rejected candidates.
    Reasons summarize the recorded VLM outputs.}
    \label{fig:supp-workspace-examples}
\end{figure*}

\paragraph{Prompt library examples.}
The library contains 100 room presets, 100 table presets, 200 paired
tabletop-surface and object-layout presets, and 20 lighting presets. The
following YAML excerpt shows three representative entries from each sampled
category together with the fixed fields.

\begin{lstlisting}[style=promptblock]
room_presets:
  - garage utility workbench room with concrete walls, metal shelving, and conduit lines
  - record store sorting corner with album bins, listening posters, and a turntable console
  - camping gear room with folded tarps, lantern shelves, and route planning maps
  # ...

table_presets:
  - tropical cane-inset table with a warm wood frame and woven rattan center panel
  - matte white laminate worktable with rounded edge banding and simple steel legs
  - brushed stainless prep table with linear grain and a thick utilitarian edge
  # ...

tabletop_presets:
  - surface_pattern: kraft butcher paper strip
    far_objects: sandwich baskets, pickle tins, and condiment cups
  - surface_pattern: gridded cutting mat
    far_objects: craft knives, rulers, and small organizers
  - surface_pattern: space rocket activity sheet
    far_objects: foam planets, sticker sheets, and colored pencils
  # ...

lighting_presets:
  - bright overcast daylight diffused through a large window
  - neutral ceiling panel lighting with even shadow control
  - warm pendant lighting focused above the far side of the table
  # ...

camera_view_fixed: >-
  a centered frontal view facing the table with an approximately 45-degree downward angle,
  with the table front edge parallel to the image horizontal axis and the camera optical axis aligned to the table center

extra_requirements:
  - Keep the near side of the table completely empty.
  - Keep all tabletop objects on the far side only.
  - Do not show any robots, robotic arms, or androids in the scene.
  - Keep the whole scene crisp and readable.
  - Avoid clutter, blur, and reflective glare.
  - Avoid transparent, translucent, glass, and acrylic materials.
  - Keep the table clearly visible and easy to access.
\end{lstlisting}

\paragraph{Prompt construction template.}
For each scene, we independently draw one entry from every library category and
sample the object count uniformly from \{3, 4, 5\}. The sampled entries and
fixed constraints are inserted into the following user-prompt template for
Qwen3-VL-8B-Instruct:

\begin{lstlisting}[style=promptblock]
Create a concise image prompt for an indoor tabletop scene.
Room: {room_preset}; table: {table_preset}.
Camera: {camera_view_fixed}.
Near side of table must be empty and reachable.
The far side contains {surface_pattern}.
Place exactly {object_count} small everyday objects on the far side only: {far_objects}.
Lighting: {lighting_preset}.
Requirements: {extra_requirements}.
\end{lstlisting}

\paragraph{Final prompt examples.}
The resulting prompts combine sampled library content with the fixed geometric
and appearance constraints in the template. Representative final prompts are:

\begin{itemize}
    \item \textbf{P1:} A crisp indoor tabletop scene centered under warm pendant
    lighting, featuring a tropical cane-inset table with a warm wood frame and woven
    rattan center panel. The near side of the table is completely empty and reachable.
    The far side displays a patterned kraft butcher paper layer, upon which sit exactly
    five small everyday objects: sandwich baskets, pickle tins, and condiment cups,
    arranged neatly. The room surrounds with folded tarps, lantern shelves, and route
    planning maps. No robots, glass, or acrylic materials. All elements sharp,
    well-lit, no blur or glare, camera at 45-degree downward angle, front edge parallel
    to frame, optical axis aligned to table center.
    \item \textbf{P2:} Library reading room with tall bookshelves and brass picture
    lights; dark rubber-topped maker table with fine grip texture and sturdy block legs,
    centered in frame at 45-degree downward angle, front edge parallel to horizon; near
    side of table completely empty and reachable; far side displays a colorful
    color-swatch strip sheet with three small everyday objects arranged neatly: paint
    chips, marker sets, and sample boards; ambient side-lit warmth from shelf lighting;
    sharp, crisp image with no blur, glare, or clutter; no transparent or glass
    materials; no robots or androids; all tabletop elements coordinated and fully
    visible.
    \item \textbf{P3:} A cozy indoor tabletop scene in a pottery glazing room: an aged
    copper caf\'e table with warm patina and gentle hammered marks, front edge parallel
    to the frame, camera centered and angled 45 degrees down. Near side of table is fully
    empty and reachable. Far side displays a decorative Scandinavian folk star runner
    pattern under a small tungsten desk-lamp glow casting a warm, crisp local pool of
    light. Positioned exactly on the far side: five small everyday objects---two rye
    bread boards, two butter knives, one berry bowl---arranged neatly without clutter.
    No robots, glass, or acrylic; scene is sharp, well-lit, and all tabletop elements
    are clearly legible and accessible.
\end{itemize}

\paragraph{Reference image and 3DGS scene generation.}
Qwen-Image-2512 generates a reference image for each final prompt at
$1280{\times}720$ using 50 inference steps. Conditioned on the final text prompt
and reference image, the panorama
stage of HY-World~2.0 generates a $1952{\times}960$ panorama using 40 inference
steps, from which the corresponding persistent 3DGS scene is produced.
Figure~\ref{fig:supp-scene-examples} shows representative renderings of the
generated scenes used to construct SplatWorlds-1K. The top row visualizes
P1--P3 from left to right, and the remaining examples further illustrate
diversity in room type, table geometry, material, layout, and illumination.

\subsection{VLM-Guided Workspace Selection}
\label{sec:supp-workspace-selection}

For each generated scene, we construct a point cloud from Gaussian centers and
color features and apply Utonia for 20-class semantic segmentation. We retain
the Gaussian points predicted as the \texttt{table} class, cluster them into
table instances using spatial connected-component analysis, and use RANSAC to
estimate an approximately horizontal support plane for each instance. Each
table edge defines a candidate working side, with the direction
from its midpoint to the table center defining the working direction. The
support plane and working direction jointly specify a candidate workspace.

Geometric validity alone is insufficient because generated tabletops may be
blurry, incomplete, or obstructed. To visually assess each candidate, we place
a virtual camera above the corresponding working side, orient it toward the
table center, and render a view at $640{\times}480$ resolution. The camera has
a $60^\circ$ vertical field of view, is positioned $0.6\,$m above the support
plane, and has a $45^\circ$ downward tilt.

Qwen3-VL-8B-Instruct scores each rendered candidate in four dimensions: rendering clarity,
visual richness, usable manipulation space, and tabletop visibility.
Let $S_{\mathrm{clarity}}$, $S_{\mathrm{richness}}$, $S_{\mathrm{workspace}}$,
and $S_{\mathrm{visibility}}$ denote the four component scores.
We compute the weighted final score as:
\begin{equation}
\begin{aligned}
S ={}& 0.4S_{\mathrm{clarity}} + 0.2S_{\mathrm{richness}} \\
     &+ 0.2S_{\mathrm{workspace}} + 0.2S_{\mathrm{visibility}} .
\end{aligned}
\label{eq:supp-workspace-score}
\end{equation}
A candidate is retained only if the VLM identifies a usable tabletop and
$S>4.5$. We select at most four workspaces per scene and at most two working
sides per table. For each accepted workspace, we store its center, normal, and
working side; these parameters determine the rigid transform from the scene
frame to a canonical robot frame.

\paragraph{VLM prompt.}
The following is the prompt used for scoring:
\begin{quote}\small
You are a robot-manipulation viewpoint evaluator. First decide whether each
image contains a usable tabletop. Prefer a large, nearby, complete tabletop
near the image center; a small, distant, or peripheral tabletop is unusable.
If no usable tabletop exists, set \texttt{has\_tabletop=false} and all scores
to zero. Otherwise score rendering clarity, visual richness, usable
manipulation space on the near side, and tabletop visibility from 0 to 10.
Return only a JSON object containing the image identifier, the four scores,
and a short reason.
\end{quote}

Figure~\ref{fig:supp-workspace-examples} shows eight representative candidates.
The four accepted views expose a centered, sufficiently complete tabletop with
usable near-side manipulation space. The rejected views either fall below the
score threshold because clutter, blur, or occlusion limits the working area, or
contain no usable tabletop because of severe blur or an off-target viewpoint;
the latter are assigned \texttt{has\_tabletop=false}.

\section{Experimental Details}
\label{sec:supp-experimental-details}

\subsection{Simulation and Task Settings}
\label{sec:supp-simulation-settings}

We use Isaac Sim~4.2 for physics simulation. Physics runs at $60\,$Hz with
a timestep of $1/60\,$s, while control commands and observations are produced
at $20\,$Hz. Observations contain one head-camera stream and two wrist-camera
streams at $640{\times}480$ resolution. Table~\ref{tab:supp-task-config}
summarizes the task-specific settings.

\begin{table*}[t]
\centering
\setlength{\tabcolsep}{2pt}
{\small
\begin{tabular}{@{}
>{\centering\arraybackslash}m{0.14\textwidth}
>{\centering\arraybackslash}m{0.10\textwidth}
>{\centering\arraybackslash}m{0.13\textwidth}
>{\centering\arraybackslash}m{0.20\textwidth}
>{\centering\arraybackslash}m{0.36\textwidth}@{}}
\toprule
\textbf{Task} & \textbf{Objects} & \textbf{Episode Length} &
\shortstack{\textbf{Initial Position Range} \\ $\boldsymbol{(x,y,z)}$} &
\textbf{Success Criterion} \\
\midrule
HandOverBottle & bottle, plate & 500 & $(\pm10,\pm10,0)\,$cm & The bottle center is 6--18 cm to the left of the plate center, with a lateral tolerance of 6 cm. \\
\cmidrule(lr){1-5}
PickPlaceLemon & lemon, plate & 400 & $(\pm10,\pm10,0)\,$cm & The lemon lies within 6 cm of the plate center in the plane. \\
\cmidrule(lr){1-5}
StackCube & two cubes & 400 & $(\pm10,\pm10,0)\,$cm & The yellow cube is on top of the blue cube, with a horizontal tolerance of 2 cm. \\
\bottomrule
\end{tabular}
}
\caption{Core simulation task configurations. Episode lengths are measured in 20 Hz control steps.}
\label{tab:supp-task-config}
\end{table*}

\begin{table*}[!t]
\parbox[t]{0.48\textwidth}{
\centering
\setlength{\tabcolsep}{3pt}
{\footnotesize
\begin{tabular}{@{}>{\raggedright\arraybackslash\bfseries}p{0.31\linewidth}>{\raggedright\arraybackslash}p{0.63\linewidth}@{}}
\toprule
Configuration & \textbf{Value} \\
\midrule
Action chunk & 50 steps \\
Batch size & 16 \\
Learning rate & $10^{-5}$ \\
AdamW & $(\beta_1,\beta_2)=(0.9,0.999)$; $\epsilon=10^{-8}$. \\
Regularization & Weight decay $10^{-4}$; no gradient clipping. \\
Training budget & 1,000 epochs; validation every 10 epochs. \\
Seed/hardware & Seed 0; $1{\times}$ NVIDIA RTX 3090. \\
\bottomrule
\end{tabular}
}
\caption{Training configurations for ACT.}
\label{tab:supp-training-act}
}\hfill
\parbox[t]{0.48\textwidth}{
\centering
\setlength{\tabcolsep}{3pt}
{\footnotesize
\begin{tabular}{@{}>{\raggedright\arraybackslash\bfseries}p{0.31\linewidth}>{\raggedright\arraybackslash}p{0.63\linewidth}@{}}
\toprule
Configuration & \textbf{Value} \\
\midrule
Action chunk & 50 steps \\
Batch size & 16 global \\
Learning rate & 1,000-step warmup to $2.5{\times}10^{-5}$; cosine decay to $2.5{\times}10^{-6}$ at step 30,000. \\
AdamW & $(\beta_1,\beta_2)=(0.9,0.95)$; $\epsilon=10^{-8}$. \\
Regularization & Weight decay $10^{-10}$; global gradient clipping at 1.0; EMA decay 0.99. \\
Training budget & 40,000 steps. \\
Seed/hardware & Seed 42; $2{\times}$ NVIDIA H20 with FSDP. \\
\bottomrule
\end{tabular}
}
\caption{Training configurations for $\pi_{0.5}$.}
\label{tab:supp-training-pi05}
}
\end{table*}

\begin{figure*}[!t]
    \centering
    \includegraphics[width=0.775\textwidth]{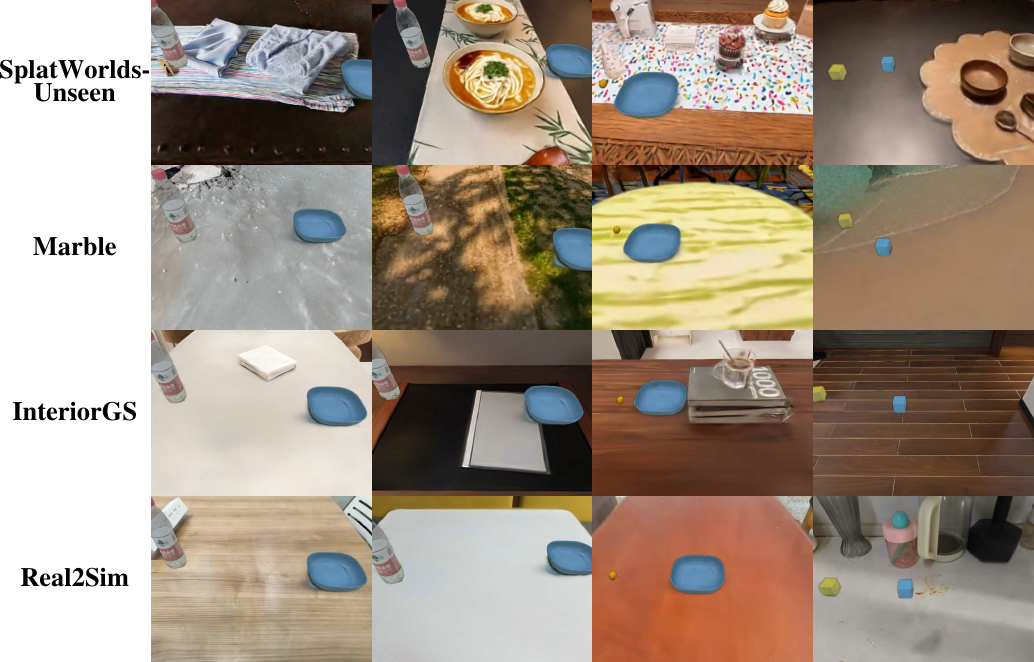}
    \caption{Representative evaluation environments from SplatWorlds-unseen,
    Marble, InteriorGS, and Real2Sim. Rows correspond to the four evaluation
    sources.}
    \label{fig:supp-benchmark-environments}
\end{figure*}

\subsection{Policy Training Details}
\label{sec:supp-training-details}

All policies are trained jointly on the three tasks using one head camera, two
wrist cameras, and 14-dimensional joint proprioception. Both policies use a
joint-position action space. ACT receives no language or task identifier,
whereas $\pi_{0.5}$ is conditioned on the fixed instruction associated with each task. For
ACT, we use the implementation provided by RoboVerse. For $\pi_{0.5}$, we use
the official implementation and fine-tune all parameters of the released base
checkpoint.
Tables~\ref{tab:supp-training-act} and~\ref{tab:supp-training-pi05} summarize the
training configurations.

\subsection{SplatWorlds-Benchmark Environments}
\label{sec:supp-benchmark}

Figure~\ref{fig:supp-benchmark-environments} shows representative
environments from the four evaluation sources, covering generated scenes,
real-scene reconstructions, and existing 3DGS assets. Training and evaluation
share neither scenes nor workspaces.

\subsection{Robot Hardware}
\label{sec:supp-robot-hardware}

\begin{figure}[htbp]
    \centering
    \includegraphics[width=0.80\columnwidth]{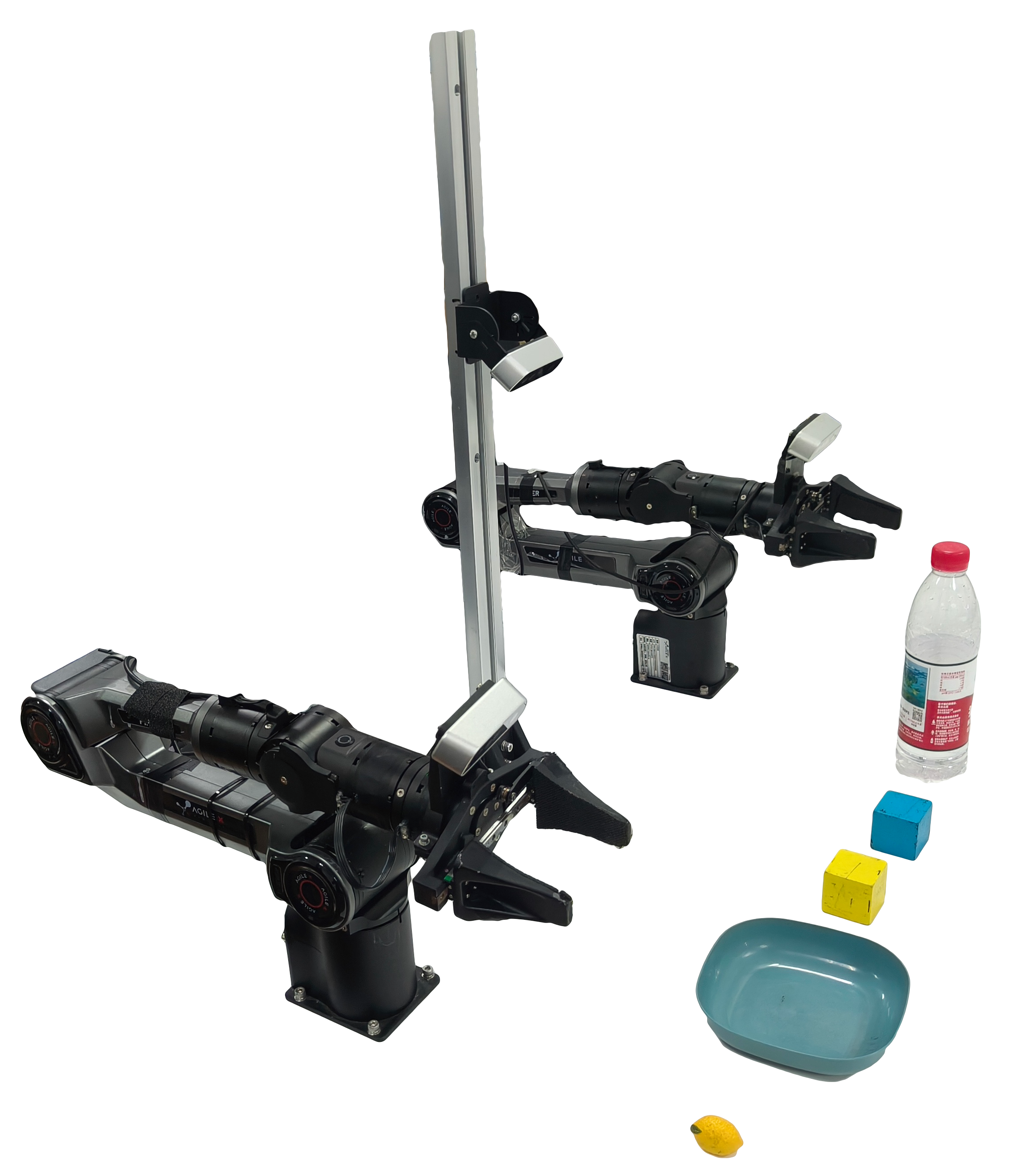}
    \caption{AgileX Cobot Magic dual-arm robot used for real-world evaluation,
    equipped with one head camera and two wrist cameras.}
    \label{fig:supp-robot-hardware}
\end{figure}

We conduct real-world experiments on an AgileX Cobot Magic dual-arm
platform equipped with one head camera and two wrist cameras
(Figure~\ref{fig:supp-robot-hardware}). The policies receive three RGB
views and 14-dimensional joint proprioception and output joint-position
actions.

\section{Additional Experimental Results}

\subsection{Unseen Object Generalization}
\label{sec:supp-unseen-objects}

\begin{figure}[htbp]
\centering
\includegraphics[width=\columnwidth]{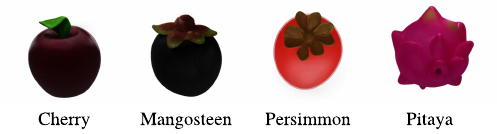}
\caption{Four unseen fruits used for object generalization evaluation in PickPlaceFruits.}
\label{fig:supp-unseen-fruits}
\end{figure}

To examine whether the benefits of visual environment diversity extend
to unseen objects, we replace the lemon in
PickPlaceLemon with four unseen fruits generated by SAM-3D-Objects
(Figure~\ref{fig:supp-unseen-fruits}), retaining the original position
ranges. We evaluate the SplatWorlds-1000 and RoboSplat-1000 $\pi_{0.5}$
policies without retraining, using 80 trials per fruit across four test scene
sources. SplatWorlds achieves 54.7\% average success versus 18.8\% for
RoboSplat and leads on all four fruits
(Table~\ref{tab:supp-unseen-objects}). These results suggest that visual
environment diversity can also benefit unseen-object generalization.

\begin{table}[htbp]
\centering
\setlength{\tabcolsep}{1pt}
{\small
\begin{tabular*}{0.98\linewidth}{@{\extracolsep{\fill}}lccccc@{}}
\toprule
\textbf{Method} & \textbf{Cherry} & \textbf{Mangosteen} & \textbf{Persimmon} & \textbf{Pitaya} & \textbf{Avg.} \\
\midrule
SplatWorlds-1000 & \textbf{40.0} & \textbf{58.8} & \textbf{42.5} & \textbf{77.5} & \textbf{54.7} \\
RoboSplat-1000 & 6.3 & 23.8 & 12.5 & 32.5 & 18.8 \\
\bottomrule
\end{tabular*}
}
\caption{PickPlaceFruits success rates (\%) averaged across four scene sources (80 trials per fruit).}
\label{tab:supp-unseen-objects}
\end{table}

\subsection{Independent Rendering Evaluation}
\label{sec:supp-independent-renderer}

To examine whether the gains extend beyond the rendering pipeline used
for training data generation, we replace 3DGS rendering with Isaac Sim
ray tracing while keeping the robot, tasks, and physics fixed. Without
retraining, we evaluate the SplatWorlds-1000 and RoboSplat-1000
$\pi_{0.5}$ policies on the same 10 tabletop materials from RoboVerse, with 10 rollouts
per material and task. SplatWorlds achieves 77.7\% average success versus
70.0\% for RoboSplat and leads on all three tasks
(Table~\ref{tab:supp-independent-renderer}). These results support visual
generalization beyond 3DGS rendering under fixed physical task conditions.

\begin{table}[htbp]
\centering
\setlength{\tabcolsep}{2pt}
{\small
\begin{tabular*}{0.98\linewidth}{@{\extracolsep{\fill}}lcccc@{}}
\toprule
\textbf{Method} & \textbf{HO} & \textbf{PP} & \textbf{SC} & \textbf{Avg.} \\
\midrule
RoboSplat-1000 & 49.0 & 75.0 & 86.0 & 70.0 \\
SplatWorlds-1000 & \textbf{67.0} & \textbf{79.0} & \textbf{87.0} & \textbf{77.7} \\
\bottomrule
\end{tabular*}
}
\caption{Success rates (\%) with Isaac Sim ray-traced observations. Each task uses 100 trials across 10 tabletop materials from RoboVerse.}
\label{tab:supp-independent-renderer}
\end{table}

\subsection{Effect of 3D Scene Structure}
\label{sec:supp-same-source}

\begin{figure}[htbp]
\centering
\includegraphics[width=\columnwidth]{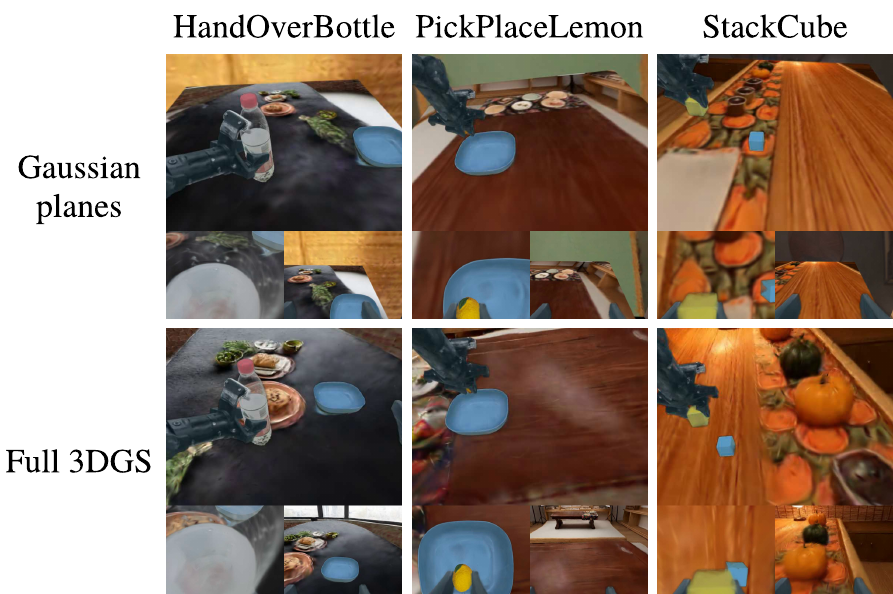}
\caption{Comparison of 3D scene structure in training observations:
Gaussian-plane backgrounds (top) and full 3DGS backgrounds (bottom) across
three tasks.}
\label{fig:supp-same-source-training}
\end{figure}

To assess the contribution of 3D scene structure under matched scene
content, we compare two background representations derived from
SplatWorlds-1K: Gaussian planes textured with scene renderings following
RoboSplat, and full 3DGS scenes
(Figure~\ref{fig:supp-same-source-training}).

Both variants use identical
interaction seeds and 1,000 training trajectories per task. On the
four-source benchmark,\onecolumn
\noindent\begin{minipage}[t]{\dimexpr(\textwidth-\columnsep)/2\relax}\vspace{0pt}
$\pi_{0.5}$ trained with full 3DGS backgrounds
achieves 82.7\% average success, compared with 70.9\% for Gaussian planes
(Table~\ref{tab:supp-same-source}). These results support the benefit of
preserving 3D scene structure when the source scene content is matched.

\par\vspace{10pt}\noindent\begin{minipage}{\linewidth}\captionsetup{type=table}
\centering
\setlength{\tabcolsep}{2pt}
{\small
\begin{tabular*}{0.98\linewidth}{@{\extracolsep{\fill}}lccccc@{}}
\toprule
\textbf{Background} & \textbf{SW-Unseen} & \textbf{Marble} & \textbf{InteriorGS} & \textbf{R2S} & \textbf{Avg.} \\
\midrule
Gaussian planes & 68.0 & 75.0 & 73.0 & 67.7 & 70.9 \\
Full 3DGS & \textbf{82.7} & \textbf{85.3} & \textbf{80.0} & \textbf{82.7} & \textbf{82.7} \\
\bottomrule
\end{tabular*}
}
\caption{Effect of 3D scene structure on policy performance: task-average success rates (\%) across four test sources. Both variants use SplatWorlds-1K scene content. R2S: Real2Sim.}
\label{tab:supp-same-source}
\end{minipage}\par\vspace{15pt}

\subsection{Difix Ablation}
\label{sec:supp-difix-ablation}

To assess the effect of diffusion-based artifact repair, we compare $\pi_{0.5}$ policies
trained with and without Difix using 50 trajectories per task. With Difix
disabled during evaluation, training with repair raises average StackCube
success across four test sources from 55.3\% to 59.3\%
(Table~\ref{tab:supp-difix-ablation}).

\par\vspace{10pt}\noindent\begin{minipage}{\linewidth}\captionsetup{type=table}
\centering
\setlength{\tabcolsep}{2pt}
{\small
\begin{tabular*}{0.98\linewidth}{@{\extracolsep{\fill}}lccccc@{}}
\toprule
\textbf{Training data} & \textbf{SW-Unseen} & \textbf{Marble} & \textbf{InteriorGS} & \textbf{R2S} & \textbf{Avg.} \\
\midrule
Without Difix & 54.0 & 53.0 & \textbf{59.0} & 55.0 & 55.3 \\
With Difix & \textbf{55.0} & \textbf{61.0} & 58.0 & \textbf{63.0} & \textbf{59.3} \\
\bottomrule
\end{tabular*}
}
\caption{Difix ablation on StackCube: success rates (\%) over 100 trials per test source. Both policies use 50 training trajectories per task. R2S: Real2Sim.}
\label{tab:supp-difix-ablation}
\end{minipage}\par
\end{minipage}\hfill%
\begin{minipage}[t]{\dimexpr(\textwidth-\columnsep)/2\relax}\vspace{0pt}
\subsection{Bootstrap Confidence Intervals}
\label{sec:supp-bootstrap}

Tables~\ref{tab:supp-scaling-bootstrap}
and~\ref{tab:supp-cross-source-bootstrap} report 95\% confidence intervals
for the main paper's diversity-scaling and cross-source results,
respectively. We use 200,000 percentile bootstrap resamples, drawing scenes
with replacement within each source, retaining all episodes per scene, and
sharing scene draws across tasks and policy configurations. These intervals
quantify scene-sampling uncertainty for fixed checkpoints and observed
scene pools, excluding training-seed variation.

\medskip
\noindent\begin{minipage}{\columnwidth}
\captionsetup{type=table}
\centering
\setlength{\tabcolsep}{3pt}
{\small
\begin{tabular*}{0.98\linewidth}{@{\extracolsep{\fill}}lccc@{}}
\toprule
\textbf{Method} & \textbf{\# Envs.} & \textbf{ACT} & $\boldsymbol{\pi}_{0.5}$ \\
\midrule
RoboVerse & 131 & 3.3~[1.0,\,6.0] & 38.7~[31.7,\,45.3] \\
\midrule
\multirow{5}{*}{RoboSplat} & 1 & 0.7~[0.0,\,1.7] & 43.3~[33.3,\,52.7] \\
 & 10 & 11.7~[7.7,\,16.0] & 54.0~[48.0,\,60.0] \\
 & 100 & 16.7~[12.3,\,21.0] & 68.3~[64.0,\,73.7] \\
 & 500 & 24.0~[18.7,\,30.0] & 74.7~[67.7,\,82.0] \\
 & 1,000 & 22.3~[16.3,\,28.0] & 73.0~[68.0,\,78.7] \\
\midrule
\multirow{5}{*}{SplatWorlds} & 1 & 0.7~[0.0,\,1.7] & 38.3~[27.3,\,49.0] \\
 & 10 & 44.3~[37.0,\,51.3] & 77.0~[71.3,\,82.3] \\
 & 100 & \textbf{69.3}~[62.3,\,76.7] & 78.0~[72.0,\,83.3] \\
 & 500 & 56.0~[51.0,\,61.3] & 81.0~[77.7,\,84.3] \\
 & 1,000 & 56.3~[51.3,\,61.3] & \textbf{82.7}~[78.0,\,86.7] \\
\bottomrule
\end{tabular*}
}
\caption{Task-average success rates (\%) with 95\% bootstrap CIs in brackets on SplatWorlds-unseen, corresponding to the Avg. columns of main-paper Tables~2--3 and Figure~4. Bold indicates the best average for each policy.}
\label{tab:supp-scaling-bootstrap}
\end{minipage}\par

\end{minipage}\par\vspace{12pt}

\noindent\begin{minipage}{\textwidth}
\captionsetup{type=table}

\centering
\setlength{\tabcolsep}{2pt}
{\small
\begin{tabular*}{\textwidth}{@{\extracolsep{\fill}}llrccccc@{}}
\toprule
\textbf{Policy} & \textbf{Method} & \textbf{\# Envs.} & \textbf{SW-U} & \textbf{Marble} & \textbf{InteriorGS} & \textbf{R2S} & \textbf{Avg.} \\
\midrule
\multirow{5}{*}{\textbf{ACT}} & RoboVerse & 131 & 3.3~[1.0,\,6.0] & 1.7~[0.3,\,3.0] & 1.3~[0.3,\,2.3] & 3.3~[0.0,\,9.3] & 2.4~[1.2,\,4.1] \\
 & RoboSplat & 100 & 16.7~[12.3,\,21.0] & 16.0~[10.3,\,21.3] & 12.7~[8.0,\,17.3] & 10.3~[5.0,\,18.0] & 13.9~[11.3,\,16.7] \\
 & RoboSplat & 500 & 24.0~[18.7,\,30.0] & 24.7~[17.3,\,32.0] & 17.7~[9.7,\,27.0] & 12.3~[6.3,\,18.3] & 19.7~[16.3,\,23.3] \\
 & SplatWorlds & 100 & \textbf{69.3}~[62.3,\,76.7] & \textbf{69.0}~[64.0,\,73.7] & \textbf{70.0}~[65.3,\,74.7] & \textbf{59.3}~[47.7,\,67.0] & \textbf{66.9}~[63.2,\,70.3] \\
 & SplatWorlds & 500 & 56.0~[51.0,\,61.3] & 58.3~[50.7,\,65.7] & 52.0~[44.7,\,59.7] & 54.7~[51.0,\,58.0] & 55.3~[52.2,\,58.3] \\
\midrule
\multirow{5}{*}{$\boldsymbol{\pi}_{0.5}$} & RoboVerse & 131 & 38.7~[31.7,\,45.3] & 55.0~[46.7,\,64.0] & 43.7~[33.7,\,54.3] & 49.0~[36.7,\,61.7] & 46.6~[41.7,\,51.5] \\
 & RoboSplat & 500 & 74.7~[67.7,\,82.0] & 70.3~[64.0,\,77.0] & 70.3~[61.0,\,78.0] & 74.3~[70.3,\,78.3] & 72.4~[69.0,\,75.8] \\
 & RoboSplat & 1,000 & 73.0~[68.0,\,78.7] & 68.3~[62.3,\,75.3] & 73.3~[65.7,\,80.0] & 73.3~[64.7,\,81.3] & 72.0~[68.5,\,75.4] \\
 & SplatWorlds & 500 & 81.0~[77.7,\,84.3] & 84.7~[81.0,\,88.3] & 79.3~[74.0,\,84.7] & 77.0~[72.7,\,81.7] & 80.5~[78.3,\,82.7] \\
 & SplatWorlds & 1,000 & \textbf{82.7}~[78.0,\,86.7] & \textbf{85.3}~[81.3,\,89.3] & \textbf{80.0}~[75.3,\,84.0] & \textbf{82.7}~[79.7,\,86.0] & \textbf{82.7}~[80.6,\,84.6] \\
\bottomrule
\end{tabular*}
}
\caption{Task-average cross-source success rates (\%) with 95\% scene-bootstrap CIs in brackets, corresponding to main-paper Table~4. Bold indicates the best task-average success rate in each column for each policy. SW-U: SplatWorlds-unseen; R2S: Real2Sim. Each source uses 300 episodes per policy configuration.}
\label{tab:supp-cross-source-bootstrap}

\end{minipage}\par\vspace{12pt}

\noindent\begin{minipage}[t]{\dimexpr(\textwidth-\columnsep)/2\relax}\vspace{0pt}
\subsection{Training Variability}
\label{sec:supp-training-variability}

To assess sensitivity to training randomness, we train $\pi_{0.5}$ on
SplatWorlds-1000 and RoboSplat-1000 using seeds 42, 43, and 44 under matched
configurations with 1,000 trajectories per task. On the four-source
benchmark, SplatWorlds achieves $82.5\pm1.6\%$ success versus
$67.4\pm4.4\%$ for RoboSplat (mean $\pm$ sample SD;
Table~\ref{tab:supp-training-variability}). SplatWorlds outperforms
RoboSplat at all three seeds.

\end{minipage}\hfill%
\begin{minipage}[t]{\dimexpr(\textwidth-\columnsep)/2\relax}\vspace{0pt}\captionsetup{type=table}
\centering
\setlength{\tabcolsep}{2pt}
{\small
\begin{tabular*}{0.98\linewidth}{@{\extracolsep{\fill}}lcccc@{}}
\toprule
\textbf{Method} & \textbf{Seed 42} & \textbf{Seed 43} & \textbf{Seed 44} & \textbf{Mean $\pm$ SD} \\
\midrule
RoboSplat-1000 & 72.0 & 66.9 & 63.3 & $67.4\pm4.4$ \\
SplatWorlds-1000 & \textbf{82.7} & \textbf{83.9} & \textbf{80.8} & $\mathbf{82.5\pm1.6}$ \\
\bottomrule
\end{tabular*}
}
\caption{Four-source, three-task success rates (\%) for $\pi_{0.5}$ across training seeds. Each checkpoint uses 1,200 evaluation episodes; SD is the sample standard deviation across the three seeds.}
\label{tab:supp-training-variability}
\end{minipage}\par

\clearpage
\subsection{Task-Specific Cross-Source Results}
\label{sec:supp-cross-source}

To examine how cross-source performance varies by task,
Tables~\ref{tab:supp-cross-source-act} and~\ref{tab:supp-cross-source-pi05}
break down the main paper's Table~4 into HandOverBottle (HO),
PickPlaceLemon (PP), and StackCube (SC). Each task uses 100 evaluation
episodes per source.
\par\vspace{26pt}

\noindent\begin{minipage}{\textwidth}
\captionsetup{type=table}
\centering
\setlength{\tabcolsep}{9pt}
{\small
\begin{tabular}{@{}llccccc@{}}
\toprule
\textbf{Method} & \textbf{\# Envs.} & \textbf{Test Source} & \textbf{HO} & \textbf{PP} & \textbf{SC} & \textbf{Avg.} \\
\midrule
\multirow{4}{*}{RoboVerse} & \multirow{4}{*}{131}
& SplatWorlds-unseen & 0.0 & 10.0 & 0.0 & 3.3 \\
& & Marble & 0.0 & 5.0 & 0.0 & 1.7 \\
& & InteriorGS & 0.0 & 4.0 & 0.0 & 1.3 \\
& & Real2Sim & 0.0 & 10.0 & 0.0 & 3.3 \\
\midrule
\multirow{8}{*}{RoboSplat}
& \multirow{4}{*}{100} & SplatWorlds-unseen & 36.0 & 12.0 & 2.0 & 16.7 \\
& & Marble & 39.0 & 7.0 & 2.0 & 16.0 \\
& & InteriorGS & 28.0 & 9.0 & 1.0 & 12.7 \\
& & Real2Sim & 25.0 & 5.0 & 1.0 & 10.3 \\
\cmidrule(lr){2-7}
& \multirow{4}{*}{500} & SplatWorlds-unseen & 27.0 & 22.0 & 23.0 & 24.0 \\
& & Marble & 33.0 & 20.0 & 21.0 & 24.7 \\
& & InteriorGS & 24.0 & 19.0 & 10.0 & 17.7 \\
& & Real2Sim & 21.0 & 7.0 & 9.0 & 12.3 \\
\midrule
\multirow{8}{*}{SplatWorlds}
& \multirow{4}{*}{100} & SplatWorlds-unseen & \textbf{74.0} & \textbf{71.0} & 63.0 & \textbf{69.3} \\
& & Marble & \textbf{77.0} & \textbf{68.0} & 62.0 & \textbf{69.0} \\
& & InteriorGS & \textbf{77.0} & \textbf{67.0} & \textbf{66.0} & \textbf{70.0} \\
& & Real2Sim & 74.0 & \textbf{51.0} & 53.0 & \textbf{59.3} \\
\cmidrule(lr){2-7}
& \multirow{4}{*}{500} & SplatWorlds-unseen & 73.0 & 26.0 & \textbf{69.0} & 56.0 \\
& & Marble & 73.0 & 33.0 & \textbf{69.0} & 58.3 \\
& & InteriorGS & 73.0 & 26.0 & 57.0 & 52.0 \\
& & Real2Sim & \textbf{81.0} & 21.0 & \textbf{62.0} & 54.7 \\
\bottomrule
\end{tabular}
}
\caption{Task-specific cross-source success rates (\%) for ACT. Bold
indicates the best result for each test source and task among the reported
configurations.}
\label{tab:supp-cross-source-act}
\par\medskip
\centering
\setlength{\tabcolsep}{9pt}
{\small
\begin{tabular}{@{}llccccc@{}}
\toprule
\textbf{Method} & \textbf{\# Envs.} & \textbf{Test Source} & \textbf{HO} & \textbf{PP} & \textbf{SC} & \textbf{Avg.} \\
\midrule
\multirow{4}{*}{RoboVerse} & \multirow{4}{*}{131}
& SplatWorlds-unseen & 22.0 & 41.0 & 53.0 & 38.7 \\
& & Marble & 22.0 & 63.0 & 80.0 & 55.0 \\
& & InteriorGS & 24.0 & 49.0 & 58.0 & 43.7 \\
& & Real2Sim & 32.0 & 47.0 & 68.0 & 49.0 \\
\midrule
\multirow{8}{*}{RoboSplat}
& \multirow{4}{*}{500} & SplatWorlds-unseen & \textbf{78.0} & 65.0 & 81.0 & 74.7 \\
& & Marble & 65.0 & 63.0 & 83.0 & 70.3 \\
& & InteriorGS & 73.0 & 65.0 & 73.0 & 70.3 \\
& & Real2Sim & \textbf{80.0} & 64.0 & 79.0 & 74.3 \\
\cmidrule(lr){2-7}
& \multirow{4}{*}{1,000} & SplatWorlds-unseen & 76.0 & 56.0 & 87.0 & 73.0 \\
& & Marble & 69.0 & 65.0 & 71.0 & 68.3 \\
& & InteriorGS & \textbf{78.0} & 61.0 & 81.0 & 73.3 \\
& & Real2Sim & 75.0 & 69.0 & 76.0 & 73.3 \\
\midrule
\multirow{8}{*}{SplatWorlds}
& \multirow{4}{*}{500} & SplatWorlds-unseen & 68.0 & 83.0 & \textbf{92.0} & 81.0 \\
& & Marble & 73.0 & \textbf{90.0} & 91.0 & 84.7 \\
& & InteriorGS & 69.0 & 83.0 & 86.0 & 79.3 \\
& & Real2Sim & 66.0 & \textbf{80.0} & 85.0 & 77.0 \\
\cmidrule(lr){2-7}
& \multirow{4}{*}{1,000} & SplatWorlds-unseen & 74.0 & \textbf{87.0} & 87.0 & \textbf{82.7} \\
& & Marble & \textbf{79.0} & 85.0 & \textbf{92.0} & \textbf{85.3} \\
& & InteriorGS & 65.0 & \textbf{88.0} & \textbf{87.0} & \textbf{80.0} \\
& & Real2Sim & 78.0 & \textbf{80.0} & \textbf{90.0} & \textbf{82.7} \\
\bottomrule
\end{tabular}
}
\caption{Task-specific cross-source success rates (\%) for $\pi_{0.5}$.
Bold indicates the best result for each test source and task among the
reported configurations.}
\label{tab:supp-cross-source-pi05}
\end{minipage}\par

\end{document}